%% file: main.tex
\documentclass{article} 
\usepackage[T1]{fontenc}
\usepackage{iclr2027_conference,times}
\usepackage{xcolor,booktabs,newunicodechar}
\usepackage{graphicx}
\usepackage{placeins}
\usepackage{makecell}
\usepackage{booktabs}

\newunicodechar{–}{--}
\newunicodechar{—}{---}

\input{math_commands.tex}

\usepackage{hyperref}
\usepackage{url}
\hypersetup{hidelinks}
\usepackage{multirow}

\newcommand{\trekrevised}[1]{#1}
\newcommand{\trekfigureslot}[3]{%
  \IfFileExists{#1}{%
    \includegraphics[width=\linewidth,height=#2,keepaspectratio]{#1}%
  }{%
    \fbox{\begin{minipage}[c][#2][c]{\dimexpr\linewidth-2\fboxsep-2\fboxrule\relax}
      \centering
      \textbf{Reserved artwork slot --- author figure to be supplied}\par\medskip
      \texttt{\detokenize{#1}}\par\medskip
      \begin{minipage}{0.91\linewidth}\raggedright #3\end{minipage}
    \end{minipage}}%
  }%
}

\title{TREK: Benchmarking Reaction-Level\\Transition-State Ensemble Recovery}

\author{
Yaotian Yang$^{1*}$, Jiangjie Qiu$^{1*}$, Zhiyao Luo$^{2}$, Honghao Chen$^{1}$, Han Tang$^{3}$, Zhiyi Xia$^{4}$, \\
\textbf{Zirong Wu$^{1}$, Yifei Zhang$^{5}$, Ruifeng Li$^{6\dagger}$} \\
\textnormal{$^{1}$Tsinghua University \quad $^{2}$ByteDance \quad $^{3}$University of Copenhagen \quad $^{4}$DP Technology} \\
\textnormal{$^{5}$Beijing Normal University \quad $^{6}$Zhejiang University} \\
\textnormal{$^{*}$Equal contribution. \quad $^{\dagger}$Corresponding author: \texttt{lirain1206@gmail.com}}
}

\iclrfinalcopy 
\begin{document}

\maketitle
\lhead{Preprint}
\raggedbottom

\begin{abstract}
Accurate transition-state generation for a known reactant--product pair does not establish recovery of the alternatives associated with a reaction. Measuring this broader capability requires a benchmark whose unit is the reaction and whose output is a set. We introduce \textbf{TREK} (Transition-state Recovery for Ensemble Kinetics), a benchmark for budgeted TS-ensemble recovery from complete retained reactant and product conformer sets. Constructed from 10,073 Transition1x reactions via GOAT-inspired endpoint exploration, same-level GFN2-xTB source control, and $0.10$~\AA{} re-clustering, TREK organizes 1,666 reactions and 19,812 candidate endpoint pairs around 5,793 reference targets: 1,666 original source TSs plus 4,127 newly discovered geometry families. Two controlled tasks distinguish known-pair single-proposal generation from reaction-level recovery with target-blind pair selection and a shared budget. Pair-aware one-to-one matching measures reference recovery, while stagewise decomposition attributes gaps to selection, capacity, and geometry/diversity. Across five generators, leading models achieve 82.8--88.7\% known-pair hit rates on source-test reactions at $0.50$~\AA{}, alongside 52.5--61.0\% complete-set recovery. Selection and geometry/diversity dominate over slot capacity, and candidate deduplication separates single-shot precision from effective exploration. Even the five-model union leaves 352 reactions incompletely recovered despite hitting every reaction at least once. Frozen ORCA/B97-3c and bidirectional IRC audits over 287 reference candidates and 83 stratified model guesses further distinguish structural matching from full-chain physical refinement. The TREK dataset is publicly available at \url{https://huggingface.co/datasets/yaotianvector/Trek}.
\end{abstract}

\section{Introduction}\label{section:introduction}
\input{Files/01_introduction}

\vspace{-10pt}
\section{Related Work}\label{section:related_work}
\vspace{-5pt}

\input{Files/02_related_work}

\vspace{-10pt}
\section{TREK Benchmark}\label{section:method}
\vspace{-5pt}
\input{Files/03_method}


\FloatBarrier
\vspace{-1mm}
\section{Results}\label{section:experiment}
\vspace{-1mm}
\input{Files/04_experiment}

\FloatBarrier
\begin{samepage}
\section{Conclusion}\label{section:conclusion}

\input{Files/05_conclusion}
\par
\end{samepage}

\newpage
\section*{AI use statement}
We used large language model tools to assist with manuscript drafting
and language editing, literature searches and reference checks, and
LaTeX typesetting, table preparation, and figure preparation.
Additionally, AI assistance included writing scripts for document
consistency checks and figure export. The authors reviewed the
AI-assisted text and artifacts and verified the numerical results
reported in the manuscript against the original experimental records.
The authors take full responsibility for the final manuscript,
including its scientific claims, references, code, and other
associated artifacts.

\par

\bibliography{iclr2027_conference}
\bibliographystyle{iclr2027_conference}

\clearpage
\appendix
\input{Files/06_appendix}

\end{document}

%% file: math_commands.tex
\usepackage{amsmath,amsfonts,bm}

\def\eqref#1{equation~\ref{#1}}

\def\1{\bm{1}}

\DeclareMathAlphabet{\mathsfit}{\encodingdefault}{\sfdefault}{m}{sl}
\SetMathAlphabet{\mathsfit}{bold}{\encodingdefault}{\sfdefault}{bx}{n}

\newcommand{\R}{\mathbb{R}}



%% file: Files/01_introduction.tex


Transition states (TSs) characterize saddle regions of the potential energy surface that connect reactant and product states, providing a structural basis for understanding reaction mechanisms and kinetics \citep{TS_theory, transition_path_theory, TS_intro, TS_methods}. Conventional TS search
methods, including NEB \citep{henkelman2000improved, elastic_method}, GSM \citep{zimmerman2013reliable}, and the dimer method \citep{henkelman1999dimer}, locate saddle points through iterative
energy- and force-based optimization, often at substantial computational
cost. Recent learning-based approaches instead directly predict or generate TS geometries from reactant--product (R/P) structures \citep{pattanaik2020generating, makos2021generative, duan2023accurate, React-OT, TS-DFM, MolGEN, RobustTSGen}; see \citet{wang2025machine} and \citet{beaglehole2025machine} for recent reviews. Despite substantial methodological progress, these models are predominantly evaluated in a pair-conditioned setting: given a predefined R/P geometry pair, a model is assessed by whether it can recover an associated reference TS.


However, pair-conditioned evaluation captures only a local view of the
TS landscape of a reaction. A reaction can involve multiple
reactant and product conformations, yielding multiple plausible endpoint
combinations and \trekrevised{multiple distinct TS structures} or reaction channels. Prior studies
have shown that conformational sampling and mechanistic exploration can reveal
multiple TS candidates for the same reaction, with
different geometries and activation barriers
\citep{zhao2022conformational, choi2023prediction, zhao2023comprehensive, schmid2026rapid}.
These methods highlight the importance of moving beyond a single
predefined R/P pair and considering TS multiplicity at the reaction level.
TREK's own DFT/IRC audit points the same way: among 19 reactions with source-separated, endpoint-consistent alternatives, 8 contain one below the source TS and 15 contain one within 3~kcal/mol of it (Appendix~\ref{app:energy}).
Yet existing learning-based benchmarks \citep{schreiner2022transition1x} predominantly evaluate individual
R/P--TS instances rather than how well a model recovers the collection of
distinct TS alternatives associated with a reaction. Consequently, strong
pair-conditioned accuracy does not necessarily imply broad reaction-level
coverage, leaving multi-TS recovery without systematic evaluation.

\begin{figure}[!t]
\vspace{-3mm}
    \centering
    \trekfigureslot{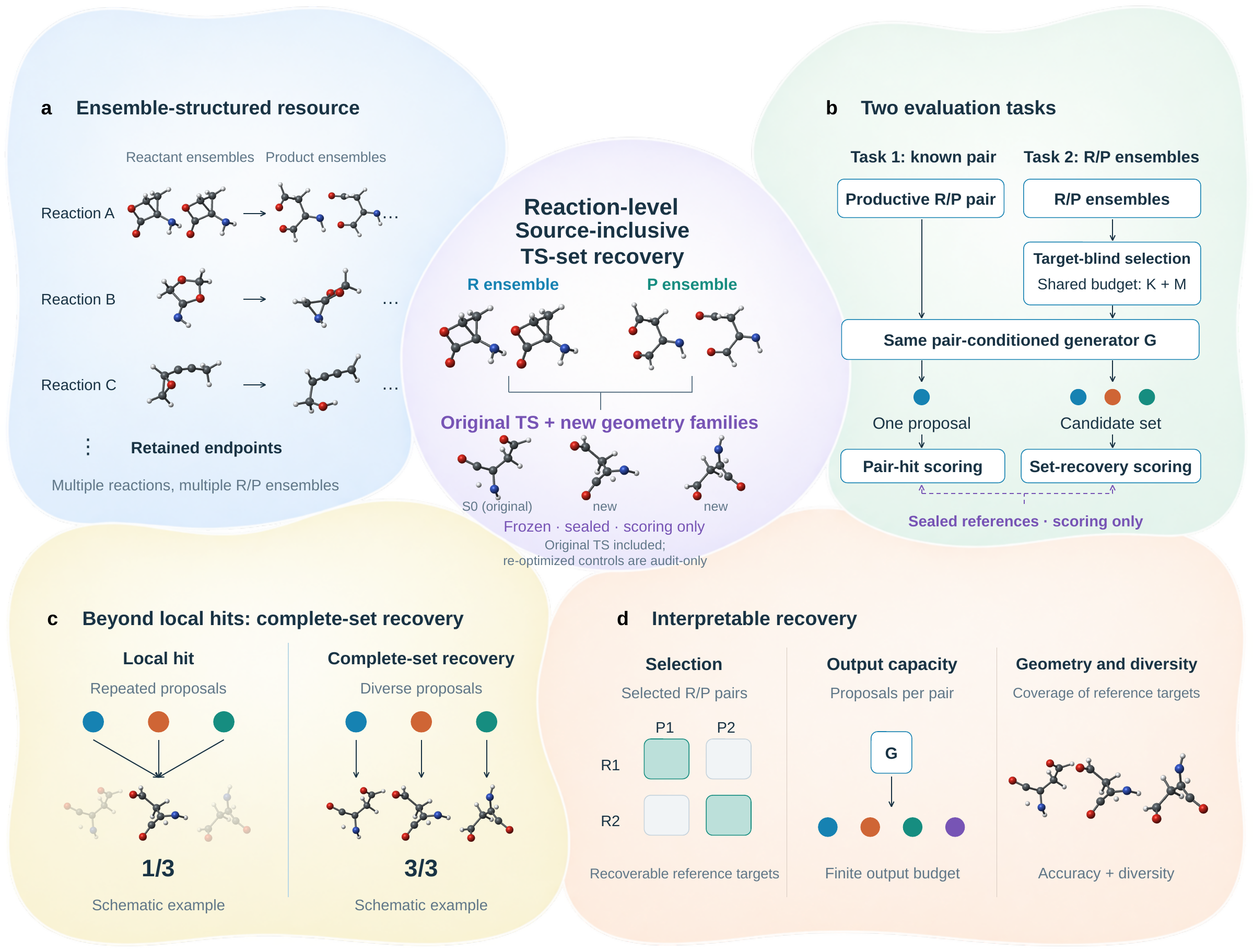}{0.52\textheight}{%
      \textbf{Teaser / overview.}
      Left: one supplied R/P pair and one matching TS.
      Center: complete retained R/P ensembles and a finite proposal budget.
      Right: a recovered TS set, with first-hit, coverage, and completeness
      explicitly distinguished. End with the geometry/capacity/complementarity
      questions that TREK makes measurable. Molecular examples are schematic.}
    \caption{\textbf{From an accurate individual TS to reaction-level ensemble recovery.}
    (a) Retained R/P ensembles support each original source TS and newly discovered TS geometry families; re-optimized source controls serve only the construction audit.
    (b) The same pair-conditioned generator is evaluated with a known productive pair or target-blind pair selection and a shared reaction-level budget; references are sealed during inference.
    (c) Schematic examples distinguish repeated local hits (1/3 targets) from complete-set recovery (3/3).
    (d) Selection, output capacity, and geometry/diversity provide a stagewise account of recovery.}
    \label{fig:overview}
    \vspace{-3mm}
\end{figure}

To address this gap, we introduce \textbf{TREK} (\underline{\textbf{T}}ransition-state \underline{\textbf{R}}ecovery for \underline{\textbf{E}}nsemble \underline{\textbf{K}}inetics), a benchmark formulating reaction-level TS-ensemble recovery as a budgeted learning problem (Figure~\ref{fig:overview}). Starting from 10,073 Transition1x reactions, GOAT-inspired exploration, same-level GFN2-xTB source control, and $0.10$~\AA{} re-clustering identify 1,666 reactions with newly discovered alternatives. Combining their original R/P--TS records with accepted discoveries yields 19,812 candidate pairs and 5,793 targets: 1,666 original TSs plus 4,127 new geometry families. Two controlled tasks measure recovery of this source-inclusive set from retained endpoint ensembles under a fixed budget.

TREK provides three actionable capabilities: a common target-blind selector and shared budget placing pair-conditioned generators within one ensemble system; pair-aware one-to-one target matching rewarding distinct coverage; and stagewise decomposition attributing shortfalls to selection, capacity, or geometry/diversity. Frozen ORCA/B97-3c and bidirectional IRC audits \citep{fukui1981path} complement structural evaluation with physical evidence for reference qualification, coordinate sensitivity, and downstream model refinement.

Across five generators, leading models reach 82.8--88.7\% known-pair hit rates on source-test reactions at $0.50$~\AA{}, whereas complete-set recovery is 52.5--61.0\%. Pair selection and geometry/diversity---not slot capacity---govern the remaining gap: RobustTSGen \citep{RobustTSGen} incurs 941 selection, 15 capacity, and 505 geometry/diversity losses among 1,461 unmatched targets. Budget curves and candidate deduplication separate single-shot precision from effective multi-sample diversity. Cross-model pooling achieves a first hit on every reaction yet leaves 352 reference sets incomplete, making the distinction between local success and ensemble coverage explicit.
Our contributions are fourfold:
\begin{enumerate}
    \item We introduce TREK, a reaction-level multi-TS benchmark combining 1,666 original TSs and 4,127 same-level-controlled new geometry families with retained endpoint ensembles and productive-pair relations, supported by frozen ORCA/B97-3c and IRC audits.
    \item We establish a controlled ensemble-recovery protocol bridging known-pair generation and budgeted reaction-level recovery under a common target-blind selector and shared allocation rules.
    \item We develop a set-level explanatory framework combining pair-gated/ungated target matching, stagewise loss decomposition, and within-pair candidate deduplication to attribute recovery gaps.
    \item We provide empirical insights across budgets, deduplication controls, and physical DFT/IRC subsets, separating single-shot precision from effective diversity and structural matching from full-chain refinement.
\end{enumerate}


%% file: Files/02_related_work.tex
\paragraph{Transition State Prediction and Benchmarking}
Learning-based TS prediction has predominantly been studied at the pair level, where a model predicts or generates a TS structure for
a predefined reactant--product (R/P) geometry pair. Early approaches directly
predict TS geometries from individual R/P pairs
\citep{pattanaik2020generating,makos2021generative,jackson2021tsnet,choi2023prediction}, while datasets such as
Transition1x \citep{schreiner2022transition1x} and other quantum-chemical reaction datasets \citep{grambow2020reactants,spiekermann2022high} have enabled increasingly
expressive generative models, including diffusion-, transport-, and
flow-based approaches
\citep{duan2023accurate,kim2024diffusion,React-OT,galustian2025goflow,TS-DFM,MolGEN,RobustTSGen,UniTS-Gen,QIU2026}, which build on equivariant diffusion and flow matching \citep{hoogeboom2022equivariant,lipman2023flow}.
Despite substantial methodological progress, evaluation in this setting
typically treats each predefined R/P pair as an independent instance with one
designated TS.

Beyond pair-level prediction, recent studies have increasingly considered
multiple TS structures associated with the same reaction. Conformational
sampling has revealed multiple endpoint configurations and corresponding TS
structures \citep{choi2023prediction, zhao2022conformational, zhao2023comprehensive}, with RGD1 providing
multiple TS conformations discovered through such sampling \citep{zhao2023comprehensive}.
More recently, racerTS explicitly benchmarks TS conformer-ensemble generation
from an input TS structure and reaction-center information \citep{schmid2026rapid}.
These advances establish the importance of TS multiplicity, but do not address
a complementary reaction-level problem: recovering a structured set of TS
references directly from reactant and product conformational ensembles under
a finite generation budget. TREK targets this setting by jointly evaluating
endpoint-pair selection, proposal allocation, and set-level TS recovery, while
decomposing unrecovered references into selection, allocation/capacity, and
geometry/diversity failures.

\paragraph{Automated Reaction Exploration}
Outside learned generators, automated reaction-network exploration \citep{dewyer2018methods,TS_intro} discovers reaction channels by systematically perturbing or driving molecular systems, e.g., artificial-force-induced reaction in GRRM \citep{maeda2013systematic}, the ab initio nanoreactor \citep{wang2014discovering}, and graph-enumeration workflows such as YARP \citep{zhao2021simultaneously}; conformer search tools \citep{pracht2020crest,desouza2025goat} and surrogate- or machine-learned-potential-accelerated path searches \citep{koistinen2017nudged,schreiner2022neuralneb} further reduce the cost of locating saddle points. These pipelines produce many TSs per reaction but do not define how a generative model should be scored against such a multiplicity. TREK reuses this exploration toolkit only to construct references, and evaluates learned generators against the resulting ensembles.

\paragraph{Set-Level Evaluation of Molecular Generation}
Molecular conformer generation is routinely evaluated at the ensemble level: models such as ConfGF \citep{shi2021learning}, GeoMol \citep{ganea2021geomol}, GeoDiff \citep{xu2022geodiff}, and torsional diffusion \citep{jing2022torsional} are scored on GEOM \citep{axelrod2022geom} by coverage and matching between generated and reference conformer sets. More broadly, distribution-level molecular generation benchmarks such as GuacaMol \citep{brown2019guacamol} and MOSES \citep{polykovskiy2020moses}, precision--recall metrics that separate sample quality from coverage \citep{sajjadi2018assessing,kynkaanniemi2019improved}, and budgeted pass@$k$ in code generation \citep{chen2021evaluating} all evaluate generators as producers of sets rather than single outputs. Dedicated benchmarks and standardized protocols have likewise driven progress in molecular and biomolecular learning \citep{wu2018moleculenet,li2025unimatch,zhu2026ncbench}. TREK brings this set-level, budget-aware view to reaction-level TS recovery, where the reference set itself is defined by a matching over endpoint pairs.

%% file: Files/03_method.tex
TREK couples a reaction-level reference resource with two controlled tasks and pair-aware set scoring. The benchmark measures \emph{how much reference support is recovered under a finite proposal budget}, then attributes the remaining gap to specific stages of inference.

\vspace{-5pt}
\subsection{Problem Formulation}
\label{sec:Problem_formulation}
\vspace{-5pt}
TREK extends pair-conditioned TS evaluation to reaction-level set recovery over
endpoint ensembles. 

\begin{figure}[!tb]
\vspace{-3mm}
    \centering
    \includegraphics[width=0.95\linewidth]{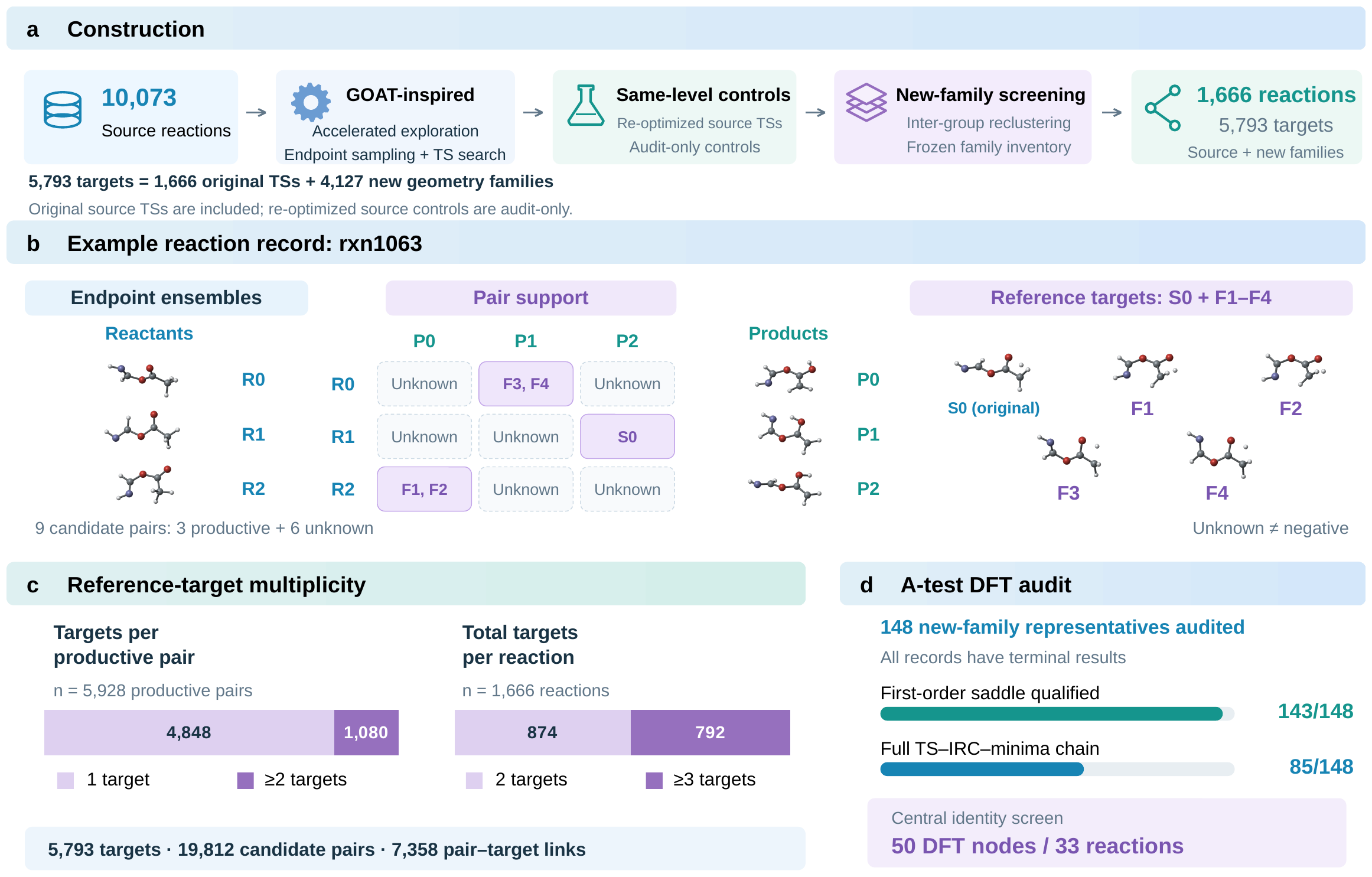}
    \caption{\textbf{TREK organizes conformational support into a reaction-level benchmark.}
    (a) GOAT-inspired exploration, same-level source controls, and $0.10$~\AA{} re-clustering yield 1,666 A-tier reactions; original R/P--TS records are retained alongside discoveries.
    (b) In \texttt{rxn1063}, three productive pairs among nine combinations support the source target S0 and four new families; six remain unknown.
    (c) Multiplicity across 5,928 productive pairs and 1,666 reactions, totaling 5,793 targets.
    (d) ORCA~5.0.3/B97-3c audit of all 148 A-tier Test new-family representatives: 143 first-order saddles and 85 complete bidirectional IRC/terminal-minimum chains. The 85 complete-chain records canonicalize into 50 operational DFT nodes across 33 reactions.}
    \label{fig:benchmark}
    \vspace{-3mm}
\end{figure}

\textbf{Worked example.} In Figure~\ref{fig:benchmark}b, retained reactant conformers ($\mathcal{R}_i$) and product conformers ($\mathcal{P}_i$) form candidate pairs $\mathcal{E}_i=\mathcal{R}_i\times\mathcal{P}_i$, separating observed productive pairs from unknown cross-combinations. A productive pair can support multiple newly discovered TS geometry families, and a family can be supported by multiple pairs. Task~1 tests a single proposal for a supplied productive pair. Task~2 exposes the complete retained endpoint ensembles without productive-pair labels and allocates a shared budget; Figure~\ref{fig:protocol}c--e illustrates this process.

For reaction $i$, let $\mathcal{R}_i$ and
$\mathcal{P}_i$ denote the retained reactant and product conformer sets comprising endpoints from accepted discoveries and the original source record, with
$\mathcal{E}_i=\mathcal{R}_i\times\mathcal{P}_i$ defining the candidate
endpoint-pair set. The reference set $\mathcal{C}_i=\{C_i^{\mathrm{src}}\}\cup\mathcal{C}_i^{\mathrm{new}}$ contains the original Transition1x TS as a singleton target and the newly discovered geometry families. Re-optimized source controls are audit-only, not additional targets. A
concrete endpoint-pair datapoint is denoted by $E=(R,P)\in\mathcal{E}_i$, where
$R\in\mathcal{R}_i$ and $P\in\mathcal{P}_i$. The relation
$\mathcal{L}_i\subseteq\mathcal{E}_i\times\mathcal{C}_i$ links productive pairs
to their supported reference targets. Given the endpoint ensemble and a finite proposal
budget, the objective is to recover as many distinct members of
$\mathcal{C}_i$ as possible. TREK evaluates this objective through two
complementary tasks: known-pair generation (Task~1 in Section~\ref{para:task_1}) and reaction-level recovery
with target-blind pair selection and a shared proposal budget (Task~2 in Section~\ref{para:task_2}).

\vspace{-5pt}
\subsection{Reaction-Level Reference Construction}
\label{sec:construction}
\vspace{-5pt}

\paragraph{Reference construction.}\label{para:construction}
Starting from all 10,073 Transition1x reactions~\citep{schreiner2022transition1x} (each retaining its original $\omega$B97X/6-31G(d) TS~\citep{chai2008systematic}), we expand endpoint support via a custom GOAT-inspired~\citep{desouza2025goat} accelerated exploration pipeline (distinct from native ORCA GOAT), followed by GFN2-xTB path searches~\citep{bannwarth2019gfn2}, Sella saddle refinement~\citep{hermes2022sella}, and directional \texttt{tblite-ASE}~\citep{bannwarth2021extended,larsen2017ase} endpoint relaxation. Within a maximum budget of 8,058,400 slots (up to 800/reaction), 4,176,151 billed slots (4,170,959 completed, 5,192 interrupted) yield 694,054 qualified converged attempts across 21,594 frozen search groups and 3,853 reactions (Appendix~\ref{app:construction}).

To separate genuine structural multiplicity from cross-level coordinate shifts ($\omega$B97X vs.\ GFN2-xTB), we apply a strict same-level screening funnel (Figure~\ref{fig:benchmark}a): 3,236 reactions pass initial cross-level screening ($>0.03$~\AA{} heavy-atom proper-RMSD from the original source TS, excluding 1,688 overlapping search groups and 617 reactions with no new group), 2,855 pass same-level GFN2-xTB source-TS control, 2,345 satisfy AB same-level separation, and \textbf{1,666 reactions} enter the primary A-tier cohort. Specifically, an A-tier new geometry family requires a qualified GFN2-xTB source control, every qualified member separated by $>0.10$~\AA{} fixed-mapping heavy-atom proper-RMSD (translation and proper rotation only, no reflection or permutation; all atoms when $<2$ heavy atoms) from the source xTB TS, and subsequent $0.10$~\AA{} inter-group re-clustering. Non-inclusion does not imply absence of an original TS; all 10,073 source reactions preserve their original Transition1x TS.

Combining accepted endpoints with unmodified original source R/P coordinates yields 4,944 $R$ and 5,036 $P$ records across 1,666 reactions; neither source endpoints nor TSs are re-optimized for inclusion. Their Cartesian products contain 19,812 candidate pairs: 5,928 productive and 13,884 unknown, not negative, cross-combinations. The 7,358 pair--target links support 5,793 targets (1,666 original TSs plus 4,127 new families), represented by 190,584 member records. Every reaction has at least two targets: 874 have two, 325 have three, and 467 have four or more. All have multiple candidate pairs; 1,080 productive pairs support multiple targets. Original TSs retain their Transition1x DFT coordinates, whereas new families retain GFN2-xTB coordinates; source/new recovery is reported separately in Appendix~\ref{app:full-tables}. Table~\ref{tab:trek_inventory} preserves the source partition without re-randomization.

\input{Tables/dataset_split}

\paragraph{Physical audit.}
Frozen ORCA~5.0.3/B97-3c \citep{neese2022orca,brandenburg2018b973c} and bidirectional IRC audits \citep{fukui1981path,gonzalez1989improved} evaluate 287 unique reference inputs (72 source controls and 215 distinct new representatives, all reaching terminal states; Figure~\ref{fig:benchmark}d, Appendix~\ref{app:dft}). Among the 148 A-tier test new representatives, 143 (96.62\%) verify as first-order saddles and 85 (57.43\%) complete full bidirectional IRC and terminal-minimum chains, canonicalizing under central structural/energetic/vibrational rules into 50 operational DFT nodes (30 nodes across 20 reactions satisfy source separation among those with complete source controls; 48 nodes / 31 reactions match expected connectivity). Complementarily, a pre-frozen stratified audit of 83 independent model guesses (44 reactions) yields 81 first-order saddles, 50 complete chains, and 45 input-graph-consistent pathways, linking structural recovery to downstream physical refinement (Appendix~\ref{app:dft-refinement}).

The new structures also broaden the observed electronic-energy landscape: among 19 reactions with endpoint-topology-supported, source-separated DFT nodes, eight contain a node below the same-level source TS and 15 contain one within $\pm3$~kcal/mol. This energetic nonredundancy supports recovering alternatives beyond a single source structure (Appendix~\ref{app:energy}).

\subsection{Two Evaluation Tasks}
\label{sec:tasks}
\label{sec:evaluation}

TREK defines two complementary tasks that progressively introduce the challenges of reaction-level TS recovery. Task 1 provides a controlled pair-conditioned baseline, whereas Task 2 evaluates recovery from the full retained endpoint ensemble under target-blind pair selection and a shared reaction-level budget.

\paragraph{Task 1: known-pair single-proposal generation.}
\label{para:task_1}
For each observed productive pair $E\in\mathcal{E}_i$, the generator receives the atomic identities and R/P coordinates and emits a single TS proposal. A pair is a hit if this proposal matches any reference target associated with $E$ through $\mathcal L_i$ under the specified structural threshold. By providing the productive pair 
and allowing only one proposal, Task~1 isolates pair-conditioned TS generation from pair selection and cross-pair proposal allocation.

\paragraph{Task 2: reaction-level recovery under a shared budget.}\label{para:task_2}
Given the retained endpoint ensembles $\mathcal{R}_i$ and $\mathcal{P}_i$,
the objective of Task~2 is to recover as many distinct reference targets in
$\mathcal{C}_i$ as possible under a finite reaction-level proposal budget.
Productive-pair labels, reference TS geometries, family identities, and
member counts are withheld during inference.

\begin{figure}[!tb]
\vspace{-3mm}
    \centering
    \includegraphics[width=\linewidth]{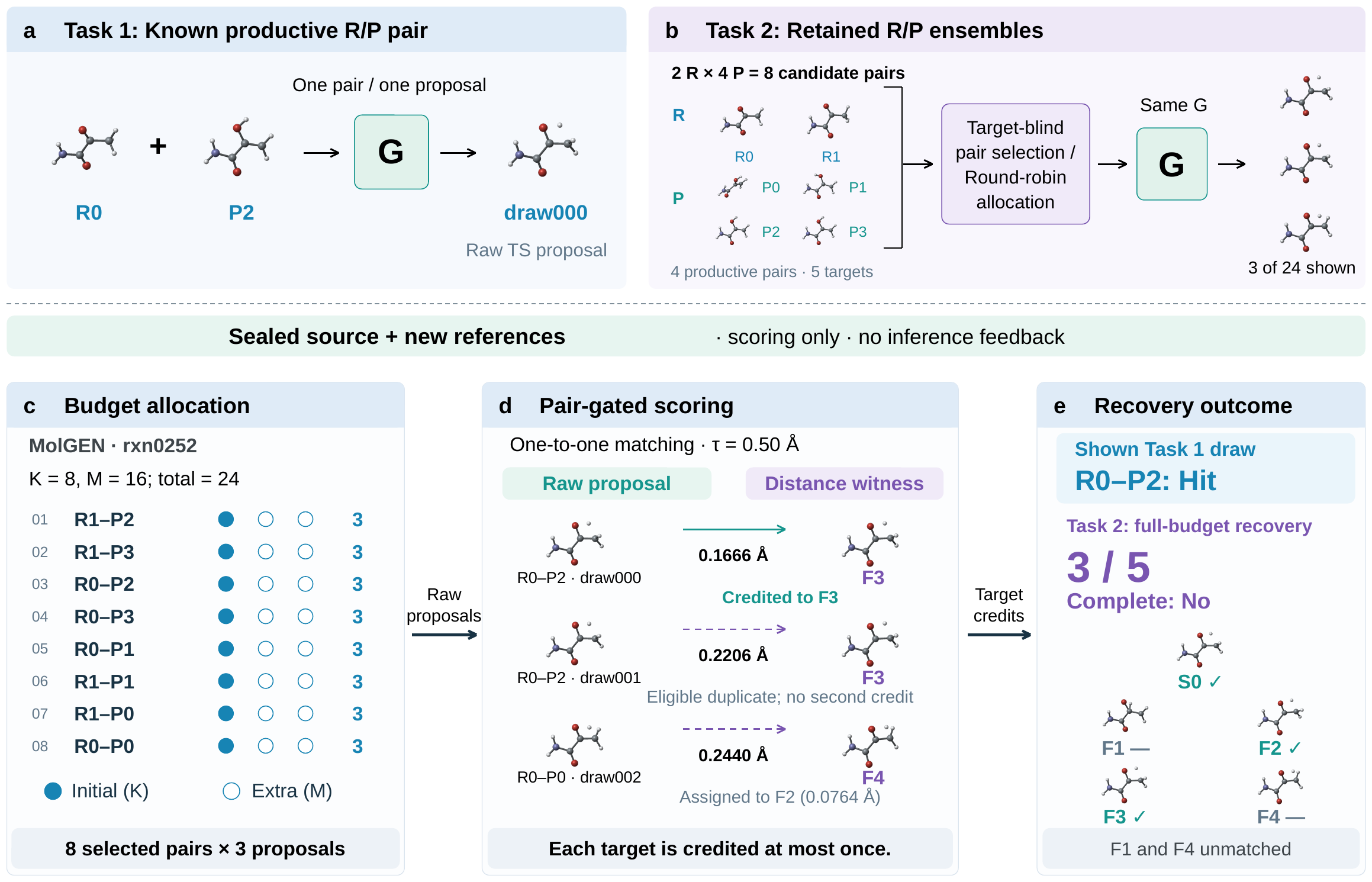}
    \caption{\textbf{A common inference wrapper separates local generation from set recovery.}
    (a,b) Frozen MolGEN predictions for \texttt{rxn0252} illustrate known-pair generation and target-blind ensemble inference; references are used only for scoring.
    (c) Top-8 selects all $K=8$ pairs; one initial proposal per pair and $M=16$ extras give 24 slots, three per pair.
    (d) Pair-gated one-to-one matching at $0.50$~\AA{} credits each target once: two eligible F3 hits earn one credit, and the F4 distance witness is assigned to F2.
    (e) The shown Task~1 proposal hits its target, while Task~2 recovers 3/5 targets (S0, F2, F3); F1 and F4 remain unmatched. Structures are raw predictions, not optimized TSs.}
    \label{fig:protocol}
    \vspace{-3mm}
\end{figure}

A common target-blind selector ranks candidate pairs in $\mathcal{E}_i$ by
increasing atom-mapped endpoint RMSD, with deterministic tie-breaking, and
selects
$
K_i=\min(8,|\mathcal{E}_i|)
$
pairs. Each selected pair receives one initial proposal, followed by
$M=16$ additional proposals shared across the reaction. The total
proposal budget is therefore
$
B_i=K_i+M\leq 24.
$
The additional proposals are allocated round-robin over the ranked pairs. Thus, $M$ denotes a shared reaction-level top-up budget,
not a separate budget assigned to each pair. For example, when $K_i=8$ and $M=16$, each selected pair receives three proposals (Figure~\ref{fig:protocol}c). Failed generation attempts consume
their assigned slots and are not replaced. Budget-prefix analyses use
$M\in\{0,4,8,16\}$, with two-model extensions (React-OT and RobustTSGen) to $M=32$ ($B_i=K_i+32$; Appendix~\ref{app:budget-results}).

TREK fixes the selector and allocator across generators, providing a common
reaction-level inference protocol without access to target multiplicity.
The initial pass exposes every selected pair at least once, while the shared
additional budget permits repeated proposals to explore alternative families
supported by the same pair. Full allocation rules appear in Appendix~\ref{app:inference}.

Together, the two tasks evaluate complementary capabilities: Task~1 isolates
TS generation from a known productive pair, whereas Task~2 jointly evaluates
target-blind pair selection, proposal allocation, and reaction-level
reference-set recovery. Section~\ref{sec:scoring} defines the set-level
matching and recovery metrics used to evaluate these outputs.


\subsection{Set-Level Scoring and Error Decomposition}
\label{sec:metrics}
\label{sec:scoring}
\vspace{-1mm}

\paragraph{Set-level scoring.}
A proposal generated from endpoint pair $E$ can match a reference target
$C\in\mathcal{C}_i$ only if $(E,C)\in\mathcal{L}_i$ and its minimum TS RMSD over admissible family members (restricted to members supported by $E$ under pair-gated scoring) is at most a structural threshold $\tau$. The original source target has exactly one member.
We compute TS RMSD using all atoms with equal-element permutation after proper
alignment and without global reflection; this all-atom scoring metric is distinct from the fixed-mapping heavy-atom RMSD used during dataset construction. After collapsing exact duplicate
proposal geometries, we construct a proposal--target bipartite graph from all
admissible matches and compute a maximum-cardinality one-to-one matching~\citep{hopcroft1973algorithm}.
Each proposal can therefore recover at most one target, and each
target is credited at most once. Among maximum-cardinality matchings, total
RMSD is minimized~\citep{hungarian}.

Let $m_i(\tau)$ denote the number of reference targets recovered
by the matching for reaction $i$, and let $N$ denote the number
of reactions. Overall reference recovery is measured by
\begin{equation}
\mathrm{Recall}_{\mathrm{micro}}(\tau)
= \frac{\sum_i m_i(\tau)}
       {\sum_i |\mathcal{C}_i|}.
\label{eq:recovery_metrics}
\end{equation}
We additionally report \emph{complete recovery} ($\mathrm{Complete}(\tau)=\frac{1}{N}\sum_i\mathbf{1}[m_i(\tau)=|\mathcal{C}_i|]$), the fraction of reactions for which
every reference target in $\mathcal{C}_i$ is recovered (the original TS plus retained new families, not every physically accessible TS). These metrics distinguish
aggregate coverage from complete recovery.\par

Alongside primary pair-gated target scoring with exact deduplication---which measures slot-allocated reference coverage under a fixed call budget---we evaluate ungated matching across all reaction target members and within-pair ordered candidate deduplication at $\epsilon\in\{0.05,0.10\}$~\AA{} prior to matching to separately measure distinct multi-modal geometric exploration (Appendix~\ref{app:matching}).

\paragraph{Error decomposition.}
To identify where recovery is lost in Task~2, let $s_i$ denote the number of
reference targets supported by the selected endpoint pairs, and let $u_i$
denote the maximum number of these targets that can be covered by the
available pair-specific proposal slots when geometry is ignored. By
construction,
\[
|\mathcal{C}_i| \geq s_i \geq u_i \geq m_i(\tau).
\]
The unrecovered targets can therefore be decomposed exactly as
\begin{equation}
|\mathcal{C}_i|-m_i(\tau)
=
\underbrace{|\mathcal{C}_i|-s_i}_{\text{selection}}
+
\underbrace{s_i-u_i}_{\text{allocation/capacity}}
+
\underbrace{u_i-m_i(\tau)}_{\text{geometry/diversity}}.
\label{eq:decomposition}
\end{equation}
The three terms distinguish targets lost because their supporting pairs are
not selected, targets that remain reachable but cannot be covered by the
available pair-specific proposal slots, and targets that remain recoverable
in principle under the frozen matching graph but are not matched within $\tau$.


%% file: Tables/dataset_split.tex
\begin{table}[!htbp]
\centering
\caption{\textbf{TREK A-tier inventory by source split.} Targets combine one original TS per reaction with new geometry families (Train: 3,824; Validation: 155; Test: 148; All: 4,127). Unobserved cross-pairs remain unknown.}
\label{tab:trek_inventory}
\normalsize
\renewcommand{\arraystretch}{1.12}
\setlength{\tabcolsep}{3pt}
\begin{tabular*}{\textwidth}{@{\extracolsep{\fill}}lrrrrrr@{}}
\toprule
Split & Reactions & \shortstack{Retained\\R / P} & \shortstack{Candidate\\pairs} & \shortstack{Productive\\pairs} & \shortstack{Unknown\\pairs} & \shortstack{Total\\targets}\\

\midrule
Train & 1,559 & 4,595 / 4,683 & 18,301 & 5,510 & 12,791 & 5,383\\
Validation & 48 & 181 / 185 & 957 & 214 & 743 & 203\\
Test & 59 & 168 / 168 & 554 & 204 & 350 & 207\\
\midrule
Total (All) & 1,666 & 4,944 / 5,036 & 19,812 & 5,928 & 13,884 & 5,793\\
\bottomrule
\end{tabular*}
\end{table}

%% file: Files/04_experiment.tex
\subsection{Experimental setup}

\paragraph{Baseline models.}\label{sec:baseline_models}
We evaluate five representative R/P-conditioned TS generators---React-OT~\citep{React-OT}, RobustTSGen~\citep{RobustTSGen}, TS-DFM~\citep{TS-DFM}, MolGEN~\citep{MolGEN}, and OA-ReactDiff~\citep{duan2023accurate}---using official checkpoints and native sampling configurations (Appendix~\ref{app:inference}; TS-initialized conformer expansion such as racerTS requires a different input interface). TREK preserves the original Transition1x~\citep{schreiner2022transition1x} source partition throughout benchmark construction: the source-test subset contains 59 reactions, 204 productive pairs, and 207 reference targets (59 original TSs plus 148 new families) (Table~\ref{tab:trek_inventory}), while full-inventory (All) analyses cover all 1,666 reactions descriptively. Because publicly released checkpoints have heterogeneous training-split provenance (e.g., OA-ReactDiff overlaps 46/59 source-test reactions in its declared training pool, while full training-ID lists for React-OT, RobustTSGen, and MolGEN are not independently established; Appendix~\ref{app:inference}), we report Test strictly as the source-test split rather than claiming jointly unseen generalization across all models.
\vspace{-1mm}

\paragraph{Task instantiation.}\label{sec:inference_settings}
For Task~1, each observed productive endpoint pair receives one TS proposal (29,640 total on All; 1,020 on Test). For Task~2, all generators share the common Top-8 selector and round-robin $M=16$ top-up budget (180,810 proposal slots on All; 36,162 per model; 1,288 per model on Test), with budget prefixes $M\in\{0,4,8,16\}$ taken along one maximal proposal sequence and two-model extensions to $M=32$ for React-OT and RobustTSGen (Appendix~\ref{app:budget-results}); failed generation attempts consume their assigned slots.
\vspace{-1mm}

\input{Tables/heldout}

\paragraph{Common evaluation protocol.}\label{sec:experimental_evaluation}
The common wrapper equalizes proposal counts rather than wall-clock compute---warm-start H100 80~GB batch throughputs span 0.0556--2.1021~s/proposal natively (0.0601--2.2311~s/proposal at common batch~16; Appendix~\ref{app:runtime})---and preserves each generator's native sampling mechanics (stochastic noise in MolGEN and OA-ReactDiff, stochastic distance-to-coordinate reconstruction in TS-DFM, and deterministic midpoint-initialized ODE integration without added noise in React-OT and RobustTSGen). Structural recovery is evaluated at $\tau\in\{0.20,0.50\}$~\AA{} (Section~\ref{sec:scoring}); reaction-bootstrap~\citep{efron1979bootstrap} 95\% intervals (59 test clusters, 2,000 replicates) and Holm-corrected~\citep{holm1979simple} paired permutation tests appear in Appendix~\ref{app:test-uncertainty}. Boldface denotes a point-estimate maximum, not statistical significance.
\vspace{-1mm}

\subsection{Task 1: Known-Pair Generation Provides a Strong Local Baseline}
\label{sec:task1-results}

At $0.50$~\AA{}, React-OT, RobustTSGen, and TS-DFM achieve source-test pair-hit rates of 88.73\%, 82.84\%, and 84.31\%, respectively (88.82\%, 89.05\%, and 88.58\% on All; Table~\ref{tab:heldout}). Their pairwise differences are unresolved after Holm correction ($p\geq0.174$). At $0.20$~\AA{}, test rates are 63.73\%, 37.75\%, and 53.43\% (28.92\% for MolGEN and 22.55\% for OA-ReactDiff); eight of ten pairwise differences are resolved, exposing fine-grained geometric precision (Appendix~\ref{app:test-uncertainty}). Split-level estimates appear in Appendix~\ref{app:full-tables}.

A pair hit establishes one local match; even an all-pair hit (62.71--71.19\% on Test for the leading trio) requires one match per productive pair, not every target. Across All, one proposal per productive pair imposes a pair--target-link recall ceiling of $5{,}928/7{,}358=80.57\%$ and a reaction-unique target ceiling of $5{,}134/5{,}793=88.62\%$ via admissible matching (75.84\% and 85.51\% on Test). TREK therefore separates local matching from reaction-level set coverage.

\subsection{Task 2: Reaction-Level Ensemble Recovery Remains Incomplete}
\label{sec:task2-results}

Under Top-8 selection and round-robin $M=16$, React-OT, RobustTSGen, and TS-DFM achieve source-test micro recalls of 81.16\%, 73.91\%, and 75.85\% at $0.50$~\AA{}, with complete-set recovery of 61.02\%, 52.54\%, and 52.54\% (Table~\ref{tab:heldout}; pairwise Holm $p\geq0.257$). MolGEN reaches 68.60\% recall and 49.15\% completeness despite a 48.53\% Task~1 pair-hit rate. Across All, RobustTSGen has the highest raw recall point estimate (74.78\%), while TS-DFM leads strict $0.20$~\AA{} recall (53.72\%). Separate source/new coverage in Appendix~\ref{app:full-tables} shows that recovering original source structures and newly discovered alternatives are distinct capabilities.

\textbf{Proposal budgets and effective candidate diversity.}
Increasing $M$ from 0 to 16 raises All recall at $0.50$~\AA{} from 66.25\% to 74.78\% for RobustTSGen and from 36.73\% to 67.67\% for MolGEN (Appendix~\ref{app:budget-results}). Extending React-OT and RobustTSGen to $M=32$ adds 26,656 slots per model and recovers 14 and 9 additional targets (+0.24 and +0.16~pp), approaching a native plateau. Because closely spaced targets can credit near-identical outputs, \textbf{within-pair $0.05$~\AA{} deduplication tests effective diversity}. The transport/flow trio retains 9,531--10,053 representatives from 36,162 slots, reaching 66.25--66.70\% All recall; MolGEN retains 33,748 and attains the highest All point estimate, \textbf{67.50\%}. Test deduplicated recall is 69.57\% for React-OT and 68.60\% for MolGEN, without a resolved difference (Appendix~\ref{app:test-uncertainty}). Diversity and single-shot precision are thus complementary.

\begin{figure}[htb]
\vspace{-3mm}
    \centering
    \includegraphics[width=\linewidth]{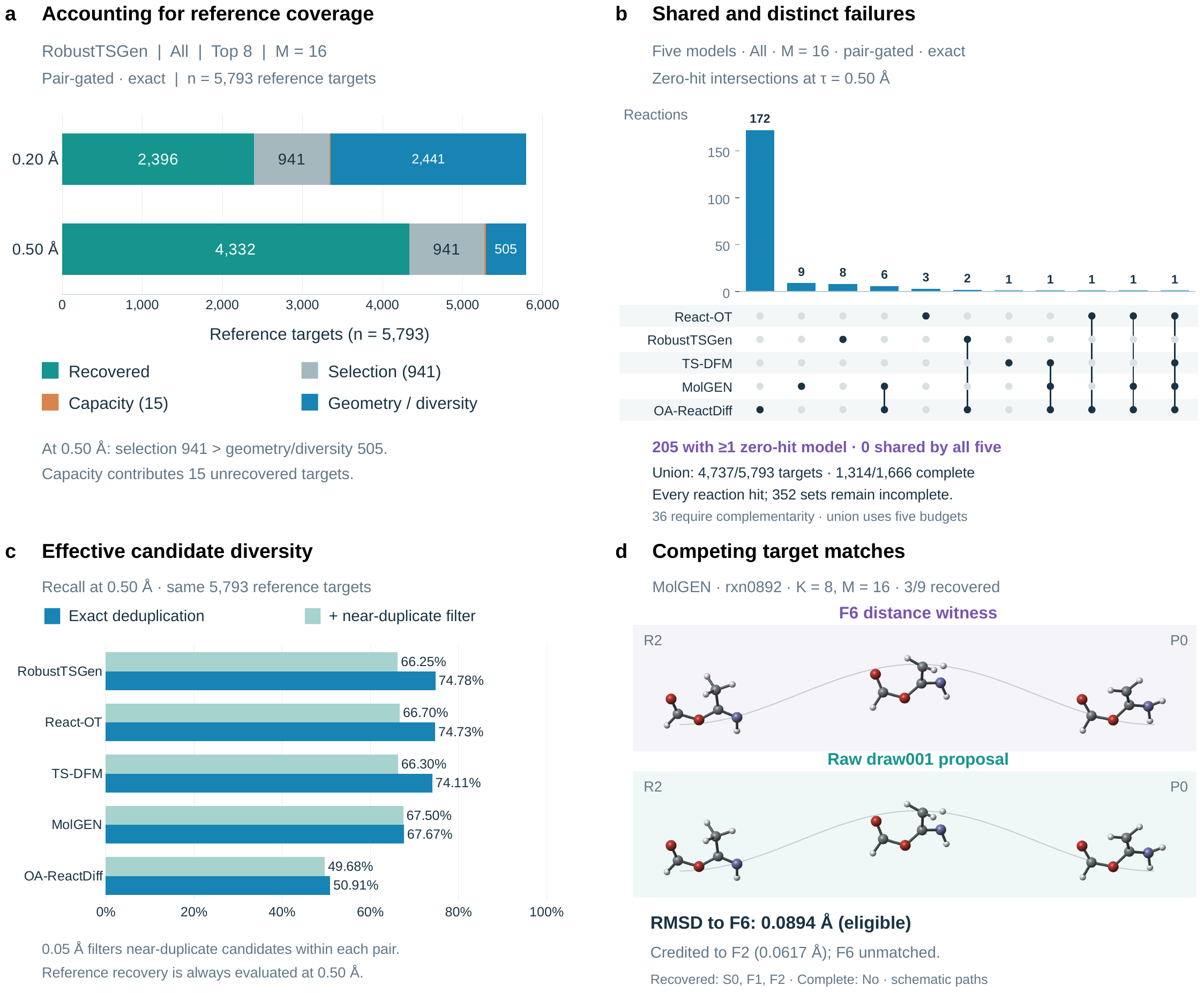}
    \caption{\textbf{TREK diagnoses the opportunities for better ensemble recovery.}
    (a) RobustTSGen loss decomposition on All (5,793 targets, Top-8/$M=16$).
    (b) Zero-hit intersections and five-budget union; no reaction is missed by every model.
    (c) Exact versus within-pair $0.05$~\AA{} candidate deduplication, evaluated at $0.50$~\AA{}.
    (d) MolGEN/\texttt{rxn0892}: the F6-eligible proposal (0.0894~\AA{}) is credited to F2 (0.0617~\AA{}), leaving F6 unmatched (3/9 recovered); curves are schematic, not IRC.}
    \label{fig:diagnostics}
    \vspace{-3mm}
\end{figure}

\subsection{Error Analysis: Where Does Ensemble Recovery Fail?}
\label{sec:error-analysis}
Figure~\ref{fig:diagnostics} summarizes the stagewise loss decomposition (a), zero-hit intersections and union coverage (b), candidate-deduplication sensitivity (c), and competition under one-to-one matching (d).

\paragraph{Selection and geometry/diversity dominate over slot capacity.}
Target-blind Top-8 retains 83.76\% of targets on All and 89.86\% on Test. Across 5,793 targets, RobustTSGen's 1,461 unmatched targets at $0.50$~\AA{} decompose into \textbf{941 selection}, \textbf{15 capacity}, and \textbf{505 geometry/diversity} losses (Figure~\ref{fig:diagnostics}a). At $0.20$~\AA{}, geometry/diversity accounts for 2,441/3,397 losses (71.86\%). On the 1,384 reactions with no selection or capacity loss, its recall reaches 88.60\%. Selector comparisons and stratified results appear in Appendix~\ref{app:budget-results}.

\paragraph{A first hit does not establish complete recovery.}
Pooling five $M=16$ budgets at $0.50$~\AA{} recovers 4,737/5,793 targets (81.77\%) and completes 1,314/1,666 reactions, including 36 requiring multi-model complementarity. Every reaction receives at least one hit, yet 352 sets remain incomplete (Figure~\ref{fig:diagnostics}b). This diagnostic union separates first-hit success from completeness; it is not an equal-cost single-model comparison (Appendix~\ref{app:hard-core}).

\paragraph{Reference sensitivity and physical refinement.}
Frozen new-family-only diagnostics retain their original predictions and cohorts: xTB-to-DFT coordinate replacement and canonical-node scoring (Appendix~\ref{app:dft-coordinate}); refinement of 83 model guesses, yielding 81 saddles and 50 complete chains (Appendix~\ref{app:dft-refinement}); and tight-convergence/source-separation checks (Appendix~\ref{app:sensitivity}). These audit physical refinement independently of the source-inclusive structural scores.

%% file: Tables/heldout.tex
\begin{table}[!htbp]
\centering
\caption{\textbf{Local hits and source-inclusive ensemble recovery.} All: 1,666 reactions, 5,928 productive pairs, 5,793 targets; Test: 59 reactions, 204 pairs, 207 targets. Targets include original TSs and new families. Values are structural recovery percentages, not DFT pass rates; All includes Test. Task~2 uses Top-8, round-robin $M=16$, pair gating, and exact deduplication. All-pair hit requires one hit per productive pair; Complete requires every target. Bold marks each set's column maximum, not significance. Intervals and checkpoint provenance: Appendix~\ref{app:test-uncertainty} and~\ref{app:inference}.}
\label{tab:heldout}
\normalsize
\renewcommand{\arraystretch}{1.12}
\setlength{\tabcolsep}{3pt}
\begin{tabular*}{\textwidth}{@{\extracolsep{\fill}}llcccccc@{}}
\toprule
 & & \multicolumn{3}{c}{Task 1: known pair} & \multicolumn{3}{c}{Task 2: ensemble recovery}\\
\cmidrule(lr){3-5}\cmidrule(lr){6-8}
Generator & Set & \shortstack{Pair hit\\@0.20~\AA{}} & \shortstack{Pair hit\\@0.50~\AA{}} & \shortstack{All-pair hit\\@0.50~\AA{}} & \shortstack{Recall\\@0.20~\AA{}} & \shortstack{Recall\\@0.50~\AA{}} & \shortstack{Complete\\@0.50~\AA{}}\\

\midrule
\multirow{2}{*}{React-OT} & All & 62.18 & 88.82 & \textbf{71.91} & 52.72 & 74.73 & \textbf{63.27}\\
 & Test & \textbf{63.73} & \textbf{88.73} & \textbf{71.19} & \textbf{57.97} & \textbf{81.16} & \textbf{61.02}\\
\addlinespace[2pt]
\multirow{2}{*}{RobustTSGen} & All & 46.49 & \textbf{89.05} & 70.17 & 41.36 & \textbf{74.78} & 62.00\\
 & Test & 37.75 & 82.84 & 62.71 & 37.20 & 73.91 & 52.54\\
\addlinespace[2pt]
\multirow{2}{*}{TS-DFM} & All & \textbf{63.24} & 88.58 & 71.07 & \textbf{53.72} & 74.11 & 62.73\\
 & Test & 53.43 & 84.31 & 64.41 & 46.38 & 75.85 & 52.54\\
\addlinespace[2pt]
\multirow{2}{*}{MolGEN} & All & 27.73 & 48.04 & 17.35 & 45.80 & 67.67 & 55.52\\
 & Test & 28.92 & 48.53 & 23.73 & 43.00 & 68.60 & 49.15\\
\addlinespace[2pt]
\multirow{2}{*}{OA-ReactDiff} & All & 16.21 & 30.23 & 9.96 & 32.00 & 50.91 & 36.43\\
 & Test & 22.55 & 35.29 & 13.56 & 36.71 & 59.42 & 37.29\\
\bottomrule
\end{tabular*}
\par\smallskip\parbox{\textwidth}{\textbf{Evaluated scale:} five generators; 29,640 Task~1 proposals and 180,810 Task~2 slots on All (1,020 and 6,440 on Test). Both thresholds score the same outputs.}
\end{table}
\vspace{-4mm}

%% file: Files/05_conclusion.tex
TREK establishes reaction-level TS-ensemble recovery as a budgeted benchmark combining original source TSs, same-level-controlled new geometry families, structured endpoint inputs, and pair-aware scoring. Its two tasks connect known-pair generation to recovery of the full retained reference set. Across five generators, selection and geometry/diversity---rather than slot capacity---govern the remaining gap. Candidate deduplication separates single-shot precision from effective diversity, while cross-model pooling demonstrates that hitting every reaction does not guarantee complete-set recovery. Frozen ORCA/B97-3c audits connect structural comparisons to downstream physical refinement. These findings establish pair selection, useful proposal diversity, and refinement fidelity as measurable objectives for future TS generators.

%% file: Files/06_appendix.tex
\begingroup
\setlength{\textfloatsep}{12pt plus 3pt minus 2pt}
\setlength{\intextsep}{10pt plus 2pt minus 2pt}
\setlength{\floatsep}{10pt plus 2pt minus 2pt}
\renewcommand{\floatpagefraction}{0.70}
\makeatletter
\setlength{\@fptop}{0pt}
\makeatother

\section{Reference inventory and data partition}
\label{app:data}

Table~\ref{tab:splits} gives the source-preserving A-tier partition inherited from Transition1x \citep{schreiner2022transition1x}, without re-randomization. Reactions remain the grouping unit for construction, evaluation, and resampling. Retained endpoint sets combine accepted discovery records with the original source R/P coordinates, preserving atom order and geometry; these coordinate records are not asserted to be independently certified conformational basins. Their full Cartesian product exposes all 19,812 candidate pairs to the selector: 5,928 observed productive pairs and 13,884 unknown, not negative, cross-combinations.

\begin{table}[!htbp]
 \centering
 \caption{\textbf{TREK A-tier inventory by Transition1x source split.} Targets combine the original source TS and new families. New-family counts are 3,824/155/148 on Train/Validation/Test; original counts equal reaction counts.}
 \label{tab:splits}
 \normalsize
 \renewcommand{\arraystretch}{1.15}
 \setlength{\tabcolsep}{3pt}
 \begin{tabular*}{\textwidth}{@{\extracolsep{\fill}}lrrrrrr@{}}
  \toprule
  Split & Reactions & R / P endpoints & \shortstack{Candidate\\pairs} & \shortstack{Productive\\pairs} & \shortstack{Unknown\\pairs} & \shortstack{Total\\targets}\\
  \midrule
  Train & 1,559 & 4,595 / 4,683 & 18,301 & 5,510 & 12,791 & 5,383\\
  Validation & 48 & 181 / 185 & 957 & 214 & 743 & 203\\
  Test & 59 & 168 / 168 & 554 & 204 & 350 & 207\\
  \midrule
  Total (All) & 1,666 & 4,944 / 5,036 & 19,812 & 5,928 & 13,884 & 5,793\\
  \bottomrule
 \end{tabular*}
\end{table}

\subsection{Construction, screening funnel, and reference identity}
\label{app:construction}

\paragraph{Exploration pipeline and search accounting.}
Starting from all 10,073 Transition1x reactions \citep{schreiner2022transition1x} (each preserving its original $\omega$B97X/6-31G(d) source TS), we expand atom-mapped endpoint conformational ensembles using a custom GOAT-inspired accelerated endpoint exploration pipeline (distinct from native ORCA GOAT), followed by GFN2-xTB \citep{bannwarth2019gfn2} double-ended pathway searches \citep{henkelman2000improved, zimmerman2013reliable}, Sella first-order saddle refinement, and directional \texttt{tblite-ASE} endpoint relaxation. Across a maximum search budget of 8,058,400 slots (up to 800 per reaction), 4,176,151 billed slots comprise 4,170,959 completed evaluations (including 28,160 reused evaluations, not double-counted) and 5,192 interrupted slots. These produce 694,054 qualified converged attempts (not independent TS counts) grouped into 21,594 frozen search geometry groups across 3,853 reactions; the remaining 6,220 reactions yield no qualified converged search output (which does not imply absence of an original Transition1x TS).

\paragraph{Same-level source control and A-tier screening funnel.}
Because the original Transition1x references are computed at $\omega$B97X/6-31G(d) whereas candidate searches run at GFN2-xTB, cross-level coordinate shifts can separate geometrically equivalent saddles. We therefore enforce a multi-stage screening funnel:
\begin{enumerate}
 \item \textbf{Initial cross-level screening:} Retaining search groups whose qualified members all exceed $0.03$~\AA{} fixed-mapping heavy-atom proper-RMSD (translation and proper rotation only, no reflection or permutation; all atoms if $<2$ heavy atoms) from the original source TS excludes 1,688 overlapping search groups and 617 reactions with no remaining new group, leaving 3,236 reactions and 19,906 new search groups.
 \item \textbf{Same-level GFN2-xTB source control:} Re-optimizing and qualifying each source TS at the same GFN2-xTB/Sella level retains 2,855 source-control-qualified reactions.
 \item \textbf{Same-level separation and A-tier re-clustering:} Applying AB same-level separation retains 2,345 reactions, and enforcing the primary A-tier criterion---every qualified member of a frozen family separated by $>0.10$~\AA{} fixed-mapping heavy-atom proper-RMSD from the same-level GFN2-xTB source TS, followed by $0.10$~\AA{} inter-group re-clustering---yields the final \textbf{1,666 A-tier reactions} and \textbf{4,127 newly discovered geometry families}.
\end{enumerate}

\paragraph{Counting units and multiplicity.}
Let $\mathcal{C}_i=\{C_i^{\mathrm{src}}\}\cup\mathcal{C}_i^{\mathrm{new}}$ contain the unmodified original Transition1x TS and the retained new families. The original TS is a singleton target; its GFN2-xTB source control is used only to screen discoveries and is not counted again. The endpoint sets $\mathcal{R}_i,\mathcal{P}_i$ include the original R/P pair, and $\mathcal{L}_i\subseteq\mathcal{E}_i\times\mathcal{C}_i$ records pair--target support. Thus
\begin{equation}
 \sum_i|\mathcal{E}_i|=19{,}812,\qquad
 \sum_i|\mathcal{L}_i|=7{,}358,\qquad
 \sum_i|\mathcal{C}_i|=5{,}793,
 \label{eq:inventory}
\end{equation}
with 269 pair--target links on Test and 190,584 member records overall (188,918 new-family members plus 1,666 original TSs; Test: 9,348 = 9,289 + 59). Across All, 874 reactions have two targets, 325 have three, and 467 have at least four; 792 have multiple new families. Test has 30 two-target and 29 larger sets. All 1,666 reactions have multiple candidate pairs, and 1,080 productive pairs (48/204 Test) support multiple targets. Candidate pairs are summed per reaction, not obtained by multiplying global endpoint counts. Original and new targets retain their distinct DFT/xTB coordinate provenance; source-inclusive counts are reference identities, not a claim of uniform DFT certification.

\FloatBarrier
\section{Geometric scoring and assignment}
\label{app:matching}

For two geometries with $n$ atoms, primary benchmark scoring uses all-atom, equal-element-permutation RMSD,
\begin{equation}
 d(X,Y)=\min_{Q,t,\pi}
 \left(\frac{1}{n}\sum_{a=1}^{n}
 \|X_a-(QY_{\pi(a)}+t)\|_2^2\right)^{1/2},
 \label{eq:rmsd}
\end{equation}
where $Q\in SO(3)$ is a proper rotation, $t$ is a translation, and $\pi$ preserves atomic elements (no global reflection). This all-atom permutation-invariant scoring metric is distinct from the fixed-mapping heavy-atom RMSD used in dataset construction; thresholds across the two stages are not interchangeable. The distance from a proposal generated for pair $E$ to a reference target $C\in\mathcal{C}_i$ is the minimum RMSD over admissible qualified members of $C$: under pair-gated scoring, only members linked to $E$ are admissible; under ungated scoring, all members of $C$ are admissible. For the original source target, the member set is a singleton.

Pair selection ranks $\mathcal{E}_i$ by atom-mapped Kabsch alignment \citep{kabsch} between $R$ and $P$, breaking ties deterministically. For Task~2 recovery, exact duplicate proposal geometries are collapsed prior to maximum-cardinality one-to-one bipartite matching (minimizing total RMSD as a secondary objective). Each proposal and each reference target is matched at most once. The geometry-free capacity ceiling $u_i$ is computed by the same bipartite matching between $\mathcal{C}_i$ and pair-specific proposal slots, omitting the $\tau$ constraint.

\paragraph{Within-pair ordered candidate deduplication.}
To separate genuine multi-modal exploration from repeated near-identical outputs within a pair, we evaluate reference-blind, non-transitive sequential deduplication in proposal order: a subsequent proposal for the same pair is merged if its all-atom RMSD to any already retained representative is at most $\epsilon\in\{0.05,0.10\}$~\AA{}. Gated target matching is then recomputed over the retained representatives while holding reference targets and $\tau=0.50$~\AA{} fixed.

\section{Generator configurations, provenance, and runtime}
\label{app:inference}

\paragraph{Native model configurations and sampling mechanics.}
All five baselines use official model code and fixed checkpoints through a common coordinate and scoring wrapper without altering native solvers: React-OT \citep{React-OT} and RobustTSGen \citep{RobustTSGen} use midpoint ODE integration (NFE=10, fixed R/P-midpoint initialization, deterministic without added noise), TS-DFM \citep{TS-DFM} uses midpoint integration (step size $0.05$) with stochastic weighted L-BFGS distance-to-coordinate reconstruction, MolGEN \citep{MolGEN} uses stochastic \texttt{dopri5} sampling (\texttt{inference\_steps=50}), and OA-ReactDiff \citep{duan2023accurate} generates the TS fragment conditioned on fixed R/P fragments (150 diffusion steps, 5 resamplings, jump length 5). The source-inclusive campaign completes 350 native jobs and 8,330 reaction$\times$model evaluations, assembling 240,512 unique inference records (94,131 hash-verified reused and 146,381 newly generated). Task~1 comprises 29,640 proposal slots on All (1,020 Test), and Task~2 ($M=16$) allocates 36,162 slots/model (180,810 total; Test: 1,288/model, 6,440 total). Task overlap and larger-budget prefixes share records, so unique-record counts are not sums of task slots. All planned slots produced valid outputs.

\paragraph{Checkpoint and source-test provenance audit.}
Table~\ref{tab:checkpoint-audit} documents the training-split provenance of the evaluated public checkpoints on the 59 source-test reactions. Because training-ID lists are incomplete for several checkpoints and OA-ReactDiff overlaps the declared training pool, we report Test strictly as the Transition1x source-test split and neither claim jointly unseen generalization across all five models nor move training reactions into Test.

\begin{table}[!htbp]
 \centering
 \caption{\textbf{Checkpoint provenance audit on the 59 source-test reactions.}}
 \label{tab:checkpoint-audit}
 \normalsize
 \renewcommand{\arraystretch}{1.12}
 \setlength{\tabcolsep}{4pt}
 \begin{tabular*}{\textwidth}{@{\extracolsep{\fill}}p{0.17\linewidth}p{0.37\linewidth}p{0.39\linewidth}@{}}
  \toprule
  Generator & Known training-ID provenance & Reporting boundary\\
  \midrule
  React-OT & Complete training-ID list not established & Source-test; do not claim jointly unseen\\
  RobustTSGen & Complete training-ID list not established & Source-test; do not claim jointly unseen\\
  TS-DFM & All 59 in fixed source-code test list & Conditional on split; training history not rebuilt\\
  MolGEN & Complete checkpoint training IDs not established & Source-test; do not claim jointly unseen\\
  OA-ReactDiff & 46 train / 5 val / 8 absent from list & Overlaps training pool; 8 absent $\neq$ unseen\\
  \bottomrule
 \end{tabular*}
\end{table}

\paragraph{Measured warm-start generation throughput.}\label{app:runtime}
Table~\ref{tab:runtime} retains the frozen development-set warm-start batch generation throughput measured on the same NVIDIA H100 80~GB GPU over 64 development reactions (44 timed batches, 1,024 timed proposals, 352 warmup proposals) at both a common batch size of 16 and each model's native batch size. TS-DFM and MolGEN natively use batch size 16, so those observations are reused rather than counted as separate runs. Timings reflect batched model generation throughput only (excluding model loading, warmup, outer endpoint alignment, pair selection, scoring, and DFT) and do not represent single-molecule latency or equal-wall-clock accuracy rankings.

\begin{table}[!htbp]
 \centering
 \caption{\textbf{Warm-start generation throughput on an NVIDIA H100 80~GB GPU (64 dev reactions).} Seconds per proposal reflects batched throughput, not single-molecule latency.}
 \label{tab:runtime}
 \normalsize
 \renewcommand{\arraystretch}{1.12}
 \setlength{\tabcolsep}{4pt}
 \begin{tabular*}{\textwidth}{@{\extracolsep{\fill}}lrrrr@{}}
  \toprule
  Generator & \shortstack{Common batch 16\\(s/proposal)} & \shortstack{Native\\batch} & \shortstack{Native\\(s/proposal)} & \shortstack{Native\\(proposals/s)}\\
  \midrule
  React-OT & 0.0601 & 128 & 0.0556 & 17.98\\
  RobustTSGen & 0.0617 & 128 & 0.0563 & 17.77\\
  TS-DFM & 2.1021 & 16 & 2.1021 & 0.48\\
  MolGEN & 1.4810 & 16 & 1.4810 & 0.68\\
  OA-ReactDiff & 2.2311 & 64 & 2.0528 & 0.49\\
  \bottomrule
 \end{tabular*}
\end{table}

\subsection{Round-robin allocation and inference boundary}
\label{app:round-robin}

For selected-pair rank $j\in\{1,\ldots,K_i\}$ with $K_i=\min(8,|\mathcal{E}_i|)$, the reaction-level budget and per-pair allocation are
\begin{equation}
 B_i(M)=K_i+M,\qquad
 n_{ij}(M)=1+\left\lfloor\frac{M}{K_i}\right\rfloor
       +\mathbf{1}\!\left[j\leq M\bmod K_i\right],
 \label{eq:budget}
\end{equation}
with $M\in\{0,4,8,16\}$ for all five models and $M=32$ additionally evaluated for React-OT and RobustTSGen ($B_i(32)=K_i+32$; all reactions in this inventory have multiple candidate pairs). Budget prefixes take initial slices of the same maximal proposal sequence rather than independent resamplings. Productive-pair labels, reference TSs, family identities, and member counts remain sealed during inference.

\FloatBarrier
\section{Additional quantitative results}
\label{app:additional-results}

\subsection{Full-inventory, source-test, train, and validation point estimates}
\label{app:full-tables}

Tables~\ref{tab:known-pair} and~\ref{tab:ensemble} report Task~1 and Task~2 on All (1,666 reactions) and Test (59). Table~\ref{tab:ensemble} also separates original-source and new-family recall within the same matching: their matched counts sum to total recovery, without rematching either subset. Table~\ref{tab:ensemble-ci} reports Train (1,559) and Validation (48). All values quantify structural reference recovery, not DFT success.

\input{Tables/task1}
\input{Tables/task2}

\FloatBarrier
\subsection{Source-test confidence intervals and paired tests}
\label{app:test-uncertainty}

Table~\ref{tab:known-pair-ci} reports 95\% reaction-bootstrap intervals on 59 source-test reactions at $0.50$~\AA{} (2,000 whole-reaction resamples). Paired tests use 10,000 reaction-level sign permutations, with Holm correction across ten model pairs per metric. For React-OT, RobustTSGen, and TS-DFM, the nine comparisons across Task~1 pair hit, Task~2 recall, and Task~2 Complete have adjusted $p\geq0.174$, $0.257$, and $0.886$, respectively. Point-estimate maxima do not establish statistically resolved superiority or equivalence.

\input{Tables/task1_intervals}
\input{Tables/task2_intervals}

\paragraph{Strict geometry and effective-diversity comparisons.}
Tables~\ref{tab:supplement-ci} and~\ref{tab:supplement-paired} extend the same analysis to four settings central to the precision--diversity comparison: Task~1 pair hit and Task~2 exact-deduplication micro recall at $\tau=0.20$~\AA{}, and Task~2 micro recall at $\tau=0.50$~\AA{} after within-pair candidate deduplication at $\epsilon=0.05$ or $0.10$~\AA{}. The latter changes candidate multiplicity, not the reference-target inventory. All settings use the same 59 source-test reactions; Task~2 retains Top-8, round-robin $M=16$, and pair gating. Reaction-bootstrap intervals resample complete reaction clusters (2,000 replicates, seed 2026120301); two-sided paired tests swap model labels within reactions (10,000 permutations, seed 2026120302). Holm correction covers all ten model pairs separately within each setting, rather than pooling different settings.

At $0.20$~\AA{}, eight of ten Task~1 pairwise differences are significant after Holm correction, as are the four Task~2 exact-recall comparisons between React-OT and the other models. At $0.50$~\AA{} with either near-duplicate filter, React-OT has the highest Test point estimate (69.57\%); only its comparison with OA-ReactDiff reaches corrected $p<0.05$. The All deduplicated ranking need not coincide with Test. These analyses distinguish descriptive ordering from statistically resolved differences; nonsignificance is not equivalence. Supplementary CSVs retain all 40 interval rows and 80 paired comparisons across eight settings.

\input{Tables/supplementary_ci}
\input{Tables/supplementary_paired}

\FloatBarrier
\subsection{Selector coverage, budget scaling, and stagewise loss decomposition}
\label{app:budget-results}

\paragraph{Target-blind selector coverage.}
Table~\ref{tab:selector} summarizes productive-pair and target reachability for the target-blind minimum-endpoint-RMSD selector across $K\in\{1,2,4,8,16\}$ and compares Top-8 alternatives. Selectors read endpoint coordinates only; sealed labels are used solely to evaluate reachability.

\begin{table}[!htbp]
 \centering
 \caption{\textbf{Target-blind selector coverage (\%): productive-pair coverage vs.\ target reachability.}}
 \label{tab:selector}
 \normalsize
 \renewcommand{\arraystretch}{1.12}
 \setlength{\tabcolsep}{4pt}
 \begin{tabular*}{\textwidth}{@{\extracolsep{\fill}}lrrrr@{}}
  \toprule
  Selector & All pair & All target & Test pair & Test target\\
  \midrule
  \texttt{min\_endpoint\_rmsd} (Top-1) & 19.50 & 22.30 & 18.14 & 19.81\\
  \texttt{min\_endpoint\_rmsd} (Top-2) & 35.85 & 40.65 & 33.33 & 39.13\\
  \texttt{min\_endpoint\_rmsd} (Top-4) & 60.54 & 67.32 & 59.80 & 67.63\\
  \texttt{min\_endpoint\_rmsd} (Top-8, primary) & 78.44 & 83.76 & 81.86 & 89.86\\
  \texttt{min\_endpoint\_rmsd} (Top-16) & 90.42 & 93.60 & 90.69 & 97.10\\
  \midrule
  \texttt{min\_distance\_change} (Top-8) & 75.44 & 80.65 & 76.47 & 84.54\\
  \texttt{stable\_random} (Top-8) & 65.64 & 71.55 & 71.08 & 73.91\\
  \texttt{max\_distance\_change} (Top-8) & 57.51 & 63.02 & 71.57 & 75.85\\
  \texttt{max\_endpoint\_rmsd} (Top-8) & 55.08 & 60.26 & 66.18 & 72.46\\
  \bottomrule
 \end{tabular*}
\end{table}

\paragraph{Budget scaling and $M=32$ plateau.}
Table~\ref{tab:budget-m32} reports prefixes $M\in\{0,4,8,16\}$ for all five models and $M=32$ for React-OT and RobustTSGen. On All at $0.50$~\AA{}, doubling the top-up from $M=16$ (36,162 slots) to $M=32$ (62,818 slots; +26,656/model) adds 14 targets for React-OT (4,329 $\to$ 4,343) and 9 for RobustTSGen (4,332 $\to$ 4,341). This near-plateau is specific to these evaluated native deterministic models, not an extrapolation to the other generators.

\input{Tables/revision_budget_m32}

\paragraph{Stagewise loss accounting and capacity stratification.}
Table~\ref{tab:matching-quadrants} decomposes losses over all 5,793 targets under Top-8/$M=16$: selection retains $s=4{,}852$ (941 lost) and pair-specific allocation retains $u=4{,}837$ (15 lost). RobustTSGen's 1,461 unmatched targets at $0.50$~\AA{} comprise 941 selection (64.41\%), 15 capacity (1.03\%), and 505 geometry/diversity (34.57\%) losses. At $0.20$~\AA{}, geometry/diversity accounts for 2,441/3,397 losses (71.86\%). Table~\ref{tab:capacity-subset} stratifies total-target multiplicity and budget sufficiency: 1,665 reactions have sufficient total budget, 1,654 have $u_i=s_i$, and 1,384 have $u_i=s_i=|\mathcal{C}_i|$; Test counts are 59, 58, and 47. Every reaction now has multiple candidate pairs, so there is no single-pair subgroup.

\input{Tables/revision_matching_quadrants}
\input{Tables/revision_capacity_subset}

\FloatBarrier
\subsection{Candidate deduplication and pair-gate sensitivity}
\label{app:target-granularity}

Table~\ref{tab:candidate-dedup} compares exact gated recall, ordered within-pair deduplication ($\epsilon=0.05/0.10$~\AA{}), and ungated matching at $0.50$~\AA{}. The $0.05$~\AA{} filter reduces the transport/flow trio from 36,162 slots to 9,531--10,053 representatives, with 66.25--66.70\% All recall. MolGEN retains 33,748 representatives and has the highest All point estimate (67.50\%). On Test, React-OT reaches 69.57\% and MolGEN 68.60\%, without a resolved paired difference. These geometry-resolution-specific results do not constitute a physical DFT-success ranking.

\input{Tables/revision_candidate_dedup}

\FloatBarrier
\subsection{Complementarity, first hits, and incomplete recovery}
\label{app:hard-core}

Table~\ref{tab:union} summarizes five-model union coverage across All and Test. The union pools five $M=16$ budgets, characterizing complementarity rather than single-model equal-cost performance. At $0.50$~\AA{}, every reaction receives a hit, but 352/1,666 All reactions and 14/59 Test reactions remain incomplete. Thirty-six All reactions (two Test) require multiple models for completion. Table~\ref{tab:hard-features} contrasts first-hit and complete recovery for each generator and the union. Thus, a shared-zero-hit cohort is absent under the source-inclusive protocol, while the ensemble-completeness gap persists.

\begin{table}[!htbp]
 \centering
 \caption{\textbf{Five-model union coverage and shared zero-hit reactions (five $M=16$ budgets).}}
 \label{tab:union}
 \normalsize
 \renewcommand{\arraystretch}{1.12}
 \setlength{\tabcolsep}{4pt}
 \begin{tabular*}{\textwidth}{@{\extracolsep{\fill}}lcrrrrr@{}}
  \toprule
  Set & $\tau$ (\AA{}) & \shortstack{Matched\\targets} & \shortstack{Recall\\(\%)} & \shortstack{Complete\\rxns} & \shortstack{Shared\\zero-hit} & \shortstack{Complementarity\\complete}\\
  \midrule
  All & 0.20 & 3,962 / 5,793 & 68.39 & 883 / 1,666 & 8 & 149\\
  All & 0.50 & 4,737 / 5,793 & 81.77 & 1,314 / 1,666 & 0 & 36\\
  Test & 0.20 & 149 / 207 & 71.98 & 29 / 59 & 1 & 4\\
  Test & 0.50 & 182 / 207 & 87.92 & 45 / 59 & 0 & 2\\
  \bottomrule
 \end{tabular*}
\end{table}

\input{Tables/hard_core_features}

\FloatBarrier
\subsection{Tight-convergence and Test AB sensitivity analyses}
\label{app:sensitivity}

\paragraph{Scope of frozen diagnostics.} The following sensitivity and model-refinement studies retain their pre-frozen new-family-only inputs, predictions, and cohorts. They test construction or physical refinement separately; their scores are not the source-inclusive primary results.

\paragraph{Tight-convergence GFN2-xTB/Sella audit.}
To test whether production saddle tolerances confound source separation or family clustering, we independently re-optimize all 5,793 audit representatives (1,666 re-optimized xTB source controls + 4,127 new-family representatives; not the original DFT-source targets or all 188,918 members) at tighter GFN2-xTB/Sella convergence (\texttt{fmax=0.01}~eV/\AA{}, max 200 steps), keeping primary frozen labels unchanged. Across All (Test), 1,595 (57) source controls and 3,795 (140) new representatives qualify, yielding 3,661 (135) source-comparable representatives (70 source controls fail qualification and one encounters an error; 321 new representatives fail qualification and 11 encounter errors). Among the 3,661 comparable representatives, 682 relax to $\le 0.03$~\AA{} of the source control, 180 lie in $(0.03,0.10]$~\AA{}, and 2,799 remain $>0.10$~\AA{}, re-clustering into 1,948 tight A groups across 1,212 reactions (363 with multiple groups; on Test: 103 $>0.10$~\AA{} representatives re-cluster into 67 groups across 51 reactions). Table~\ref{tab:tight-ab} reports Test Task~2 recall across fixed-ID production representatives, tight representatives, and tight re-merged groups (note that re-merging changes target count and is not a single-variable coordinate swap).

\paragraph{Test AB sensitivity.}
Re-clustering under the broader AB same-level threshold yields 72 test reactions, 197 families, and 191 productive pairs (vs.\ 59/148/145 in A Test; 7,095 outputs comprising 4,345 hash-verified reused and 2,750 new outputs across 360 reaction$\times$model evaluations). Table~\ref{tab:tight-ab} compares the pre-frozen new-family-only A and AB protocols; cohort selection is based on source separation, not generator scores.

\begin{table}[!htbp]
 \centering
 \caption{\textbf{Tight-convergence sensitivity on Test (top) and Test AB sensitivity (bottom, \%).} Top compares Task~2 recall (.20 / .50~\AA{}) over 135 qualified fixed-ID representatives (57 rxns) and 67 tight re-merged groups (51 rxns). Bottom reports five-model evaluation on Test AB (72 rxns, 191 productive pairs, 197 families).}
 \label{tab:tight-ab}
 \normalsize
 \renewcommand{\arraystretch}{1.12}
 \setlength{\tabcolsep}{4pt}
 \begin{tabular*}{\textwidth}{@{\extracolsep{\fill}}lccc@{}}
  \toprule
  \multicolumn{4}{l}{\textit{A. Tight-convergence sensitivity on Test (Task~2 recall @0.20 / @0.50~\AA{})}}\\
  Generator & Prod.\ rep.\ same-ID (135) & Tight rep.\ same-ID (135) & Tight A re-merged (67)\\
  \midrule
  React-OT & 41.48 / 77.78 & 45.19 / 71.11 & 40.30 / 67.16\\
  RobustTSGen & 22.22 / 77.04 & 14.81 / 60.74 & 19.40 / 65.67\\
  TS-DFM & 34.07 / 74.07 & 31.11 / 73.33 & 28.36 / 70.15\\
  MolGEN & 34.81 / 76.30 & 27.41 / 68.89 & 37.31 / 76.12\\
  OA-ReactDiff & 34.81 / 63.70 & 37.78 / 66.67 & 40.30 / 67.16\\
  \midrule
  \multicolumn{4}{l}{\textit{B. Test AB sensitivity (72 rxns / 191 productive pairs / 197 families)}}\\
  Generator & T1 pair hit (@0.20 / @0.50) & T2 recall (@0.20 / @0.50) & T2 Complete (@0.50)\\
  \midrule
  React-OT & 60.73 / 85.86 & 54.31 / 84.26 & 69.44\\
  RobustTSGen & 42.93 / 85.86 & 42.64 / 83.25 & 73.61\\
  TS-DFM & 54.97 / 84.29 & 47.72 / 79.70 & 63.89\\
  MolGEN & 27.75 / 48.17 & 51.27 / 77.66 & 68.06\\
  OA-ReactDiff & 24.61 / 35.08 & 42.64 / 64.47 & 54.17\\
  \bottomrule
 \end{tabular*}
\end{table}

\FloatBarrier
\section{Frozen DFT and bidirectional IRC audits}
\label{app:dft}

\subsection{Reference DFT/IRC qualification and canonical identity}
\label{app:dft-reference}

We evaluate 287 unique reference inputs under a uniform ORCA~5.0.3/B97-3c \citep{ORCA_package, neese2022orca, brandenburg2018b973c} protocol (TS optimization, frequency check, bidirectional IRC \citep{fukui1981path, gonzalez1989improved}, and terminal-minimum optimization): 72 source controls and 215 distinct new representatives (including all 148 A-tier test new representatives; shared A/AB references are counted once). All 287 runs reached terminal states (mutually exclusive outcomes: 174 complete chains, 79 IRC-truncated diagnostic chains, 29 failed terminal minima, 4 unconfirmed TS optimizations, and 1 non-first-order stationary point). Table~\ref{tab:dft-ref-stages} separates stagewise qualification from operational canonical DFT node merging (central rule: TS RMSD $\le 0.05$~\AA{}, $|\Delta E|\le 0.10$~kcal/mol, $|\Delta \nu_{\text{imag}}|\le 50\text{ cm}^{-1}$, terminal RMSD $\le 0.10$~\AA{}, proper rotation only). For A-tier new references, 143/148 (96.62\%) pass first-order saddle checks and 85/148 (57.43\%) complete full chains, canonicalizing to 50 DFT nodes (30 nodes across 20 reactions satisfy source separation among those with complete source controls; 48 nodes / 31 reactions match expected connectivity; 1 reaction under central / 2 under strict exhibits multiple nodes for the same DFT endpoint pair).

\begin{table}[!htbp]
 \centering
 \caption{\textbf{Frozen ORCA~5.0.3/B97-3c reference audit: stagewise counts (top) and canonical DFT node merging (bottom).} All 287 planned inputs reached terminal states.}
 \label{tab:dft-ref-stages}
 \normalsize
 \renewcommand{\arraystretch}{1.12}
 \setlength{\tabcolsep}{3pt}
 \begin{tabular*}{\textwidth}{@{\extracolsep{\fill}}lrrrrr@{}}
  \toprule
  \multicolumn{6}{l}{\textit{A. Stagewise qualification counts (not mutually exclusive)}}\\
  Scope & \shortstack{Terminal /\\Planned} & \shortstack{First-order\\saddle} & \shortstack{Bidir.\\IRC} & \shortstack{Both\\minima} & \shortstack{Complete\\chain}\\
  \midrule
  All unique inputs & 287 / 287 & 282 & 199 & 253 & 174\\
  Source controls & 72 / 72 & 72 & 54 & 61 & 44\\
  Distinct new reps & 215 / 215 & 210 & 145 & 192 & 130\\
  A-tier new reps & 148 / 148 & 143 & 95 & 130 & 85\\
  \midrule
  \multicolumn{6}{l}{\textit{B. Operational canonical DFT node merging (strict / central / loose)}}\\
  Set / Rule & Complete chains & Nodes w/ new & \shortstack{Source-sep.\\nodes / rxns} & \shortstack{Expected conn.\\nodes / rxns} & \shortstack{Same-pair\\multi-node rxns}\\
  \midrule
  A / central & 85 & 50 & 30 / 20 & 48 / 31 & 1\\
  A / loose & 85 & 50 & 30 / 20 & 48 / 31 & 1\\
  A / strict & 85 & 50 & 31 / 21 & 48 / 31 & 2\\
  AB / central & 119 & 71 & 36 / 26 & 65 / 40 & 2\\
  AB / loose & 119 & 71 & 36 / 26 & 65 / 40 & 2\\
  AB / strict & 119 & 71 & 39 / 27 & 65 / 40 & 3\\
  \bottomrule
 \end{tabular*}
\end{table}

\FloatBarrier
\subsection{Electronic-energy diversity relative to source TS controls}
\label{app:energy}

\paragraph{Same-level comparison.}
To assess what the additional structures contribute beyond a single source TS, we compare final electronic energies as $\Delta E=E_{\mathrm{new}}-E_{\mathrm{source}}$ within each reaction and computational level. The DFT analysis uses ORCA~5.0.3/B97-3c for both sides, with complete bidirectional IRC and terminal-minimum chains; the xTB analysis uses GFN2-xTB family representatives and re-optimized GFN2-xTB source controls. Original Transition1x DFT energies are not mixed with xTB energies. Energies in hartree are converted using $627.509474$~kcal/mol per hartree. One representative per canonical DFT node is taken in the frozen member order, not selected by its energy.

\paragraph{Energetic contribution of the new structures.}
Figure~\ref{fig:energy-diversity} and Table~\ref{tab:energy-diversity} summarize the frozen source-separated DFT cohort (30 nodes, 20 reactions) and the full xTB inventory (4,127 families, 1,666 reactions). In the DFT cohort, 9/20 reactions contain a node below the same-level source TS and 15/20 contain one within $\pm3$~kcal/mol. Restricting to endpoint-topology-supported nodes gives 29 nodes from 19 reactions, with corresponding counts of 8/19 and 15/19. Six of these 19 reactions retain a lower-energy alternative when the decrease must exceed $0.1$~kcal/mol. At the xTB level, 604/1,666 reactions contain a lower-energy representative and 1,147/1,666 contain one within $\pm3$~kcal/mol. Together, these descriptive observations show that the new structures include energetically competitive alternatives, rather than exclusively high-energy additions.

\begin{figure}[!htbp]
 \centering
 \includegraphics[width=\linewidth]{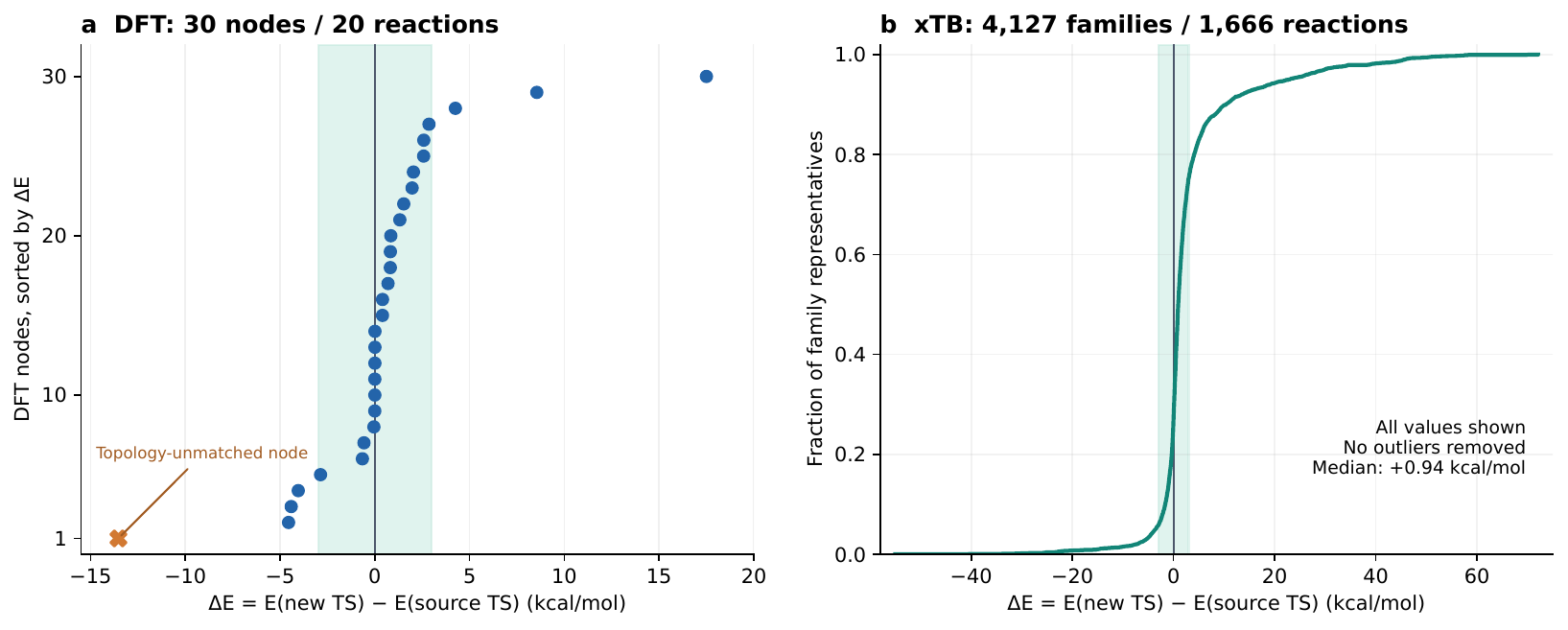}
 \caption{\textbf{New TS structures extend the observed electronic-energy landscape.}
 Left: 30 source-separated DFT nodes from 20 reactions, compared with same-level ORCA/B97-3c source TS controls. The orange cross marks the node with unmatched endpoint topology, which is retained in the frozen-cohort display and excluded from the topology-supported subset.
 Right: all 4,127 GFN2-xTB family representatives relative to their same-level source controls. The $\pm3$~kcal/mol window is descriptive; no energy-range outliers are removed.}
 \label{fig:energy-diversity}
\end{figure}

\input{Tables/supplementary_energy}

\FloatBarrier
\paragraph{Identity, counting, and robustness.}
The node \texttt{rxn1281\_\_new\_002} has $\Delta E=-13.5302$~kcal/mol but does not reproduce the expected endpoint topology under either checked bond-distance multiplier (1.20 or 1.25). It remains in the predeclared 30-node audit and is separately excluded from the 29-node topology-supported subset; it is not counted as a lower-energy alternative for the same target reaction. Fractions are reaction-level existence counts, not node counts or the 54 underlying new-member records. The largest within-node member-energy span is $0.019124$~kcal/mol; choosing the lowest- or highest-energy member instead of the frozen representative leaves all three DFT event counts in Table~\ref{tab:energy-diversity} unchanged.

Endpoint-topology agreement does not require identical endpoint conformational basins: only one of the 30 new DFT nodes shares the source's canonical endpoint-basin pair. Thus, $\Delta E$ describes relative TS electronic energies, not necessarily barrier differences from one fixed reactant conformer. The DFT cohort provides subset-level evidence, and the full xTB distribution supplies a lower-level descriptive complement. Neither the $3$~kcal/mol window nor electronic energies alone establish rates or branching fractions. Node-level energy records, source controls, topology checks, and the complete statistical outputs accompany the supplement.

\FloatBarrier
\subsection{Paired xTB-to-DFT reference coordinate replacement and canonical node scoring}
\label{app:dft-coordinate}

Table~\ref{tab:paired-dft-coordinates} evaluates two complementary DFT scoring protocols on fixed new-family-only Task~2 ($M=16$) predictions, frozen before source inclusion. In Experiment~A, we hold predictions, reference IDs, pair gating, and matching rules fixed and replace only the fixed production xTB representative with its ORCA/B97-3c coordinate (note that using a fixed representative rather than the minimum over all family members differs from minimum-member target scoring in the main table). Across 143 saddle-qualified references (55 reactions) at $0.20$~\AA{}, React-OT improves (39.86\% $\to$ 48.95\%) and OA-ReactDiff improves (32.17\% $\to$ 46.15\%), whereas RobustTSGen drops (25.87\% $\to$ 12.59\%), demonstrating model-dependent reference-level sensitivity rather than invariant rankings. Experiment~B scores the same predictions ungated against the 50 canonical DFT nodes (33 reactions, central rule); because it changes both target unit and pair gating, it is reported separately from Experiment~A.

\begin{table}[!htbp]
 \centering
 \caption{\textbf{DFT reference replacement (Experiment~A) and 50-node canonical scoring (Experiment~B, \%).} Experiment~A swaps only fixed representative coordinates under pair gating (each cell: xTB above, DFT below). Experiment~B scores ungated against 50 canonical DFT nodes (33 rxns, central rule, $M=16$).}
 \label{tab:paired-dft-coordinates}
 \normalsize
 \renewcommand{\arraystretch}{1.12}
 \setlength{\tabcolsep}{3pt}
 \begin{tabular*}{\textwidth}{@{\extracolsep{\fill}}lcccccc@{}}
  \toprule
  & \multicolumn{2}{c}{\shortstack{Exp.\ A: 143 saddles\\55 reactions}} & \multicolumn{2}{c}{\shortstack{Exp.\ A: 85 chains\\33 reactions}} & \multicolumn{2}{c}{\shortstack{Exp.\ B: 50 nodes\\ungated}}\\
  \cmidrule(lr){2-3}\cmidrule(lr){4-5}\cmidrule(l){6-7}
  Generator & @0.20~\AA{} & @0.50~\AA{} & @0.20~\AA{} & @0.50~\AA{} & \shortstack{Recall\\.20 / .50} & \shortstack{Complete\\.50}\\
  \midrule
  React-OT & \shortstack{39.86\\$\to$ 48.95} & \shortstack{80.42\\$\to$ 66.43} & \shortstack{41.18\\$\to$ 56.47} & \shortstack{76.47\\$\to$ 72.94} & 66.00 / 78.00 & 66.67\\
  \addlinespace[3pt]
  RobustTSGen & \shortstack{25.87\\$\to$ 12.59} & \shortstack{76.22\\$\to$ 53.15} & \shortstack{25.88\\$\to$ 14.12} & \shortstack{72.94\\$\to$ 52.94} & 26.00 / 62.00 & 54.55\\
  \addlinespace[3pt]
  TS-DFM & \shortstack{32.87\\$\to$ 35.66} & \shortstack{75.52\\$\to$ 65.73} & \shortstack{32.94\\$\to$ 37.65} & \shortstack{69.41\\$\to$ 64.71} & 52.00 / 66.00 & 57.58\\
  \addlinespace[3pt]
  MolGEN & \shortstack{34.27\\$\to$ 34.27} & \shortstack{76.22\\$\to$ 64.34} & \shortstack{35.29\\$\to$ 37.65} & \shortstack{75.29\\$\to$ 63.53} & 64.00 / 88.00 & 81.82\\
  \addlinespace[3pt]
  OA-ReactDiff & \shortstack{32.17\\$\to$ 46.15} & \shortstack{64.34\\$\to$ 62.94} & \shortstack{40.00\\$\to$ 51.76} & \shortstack{63.53\\$\to$ 62.35} & 76.00 / 84.00 & 78.79\\
  \bottomrule
 \end{tabular*}
\end{table}

\subsection{Stratified model-guess DFT/IRC calibration (83 independent guesses)}
\label{app:dft-refinement}

To calibrate how raw geometric RMSD translates into downstream quantum-chemical refinement, we froze a stratified diagnostic cohort from the preceding new-family-only Task~1 and Task~2 model predictions before inspecting any optimization outcomes: up to 2 distinct reactions per model$\times$task$\times$RMSD bin ($\le 0.05$, $(0.05,0.20]$, $(0.20,0.50]$, $>0.50$~\AA{}, plus an unknown-pair ``no supported target'' bin in Task~2), prioritizing descriptive endpoint-change diversity and deterministic hash ordering. Empty cells (MolGEN Task~1 $\le 0.05$~\AA{}: 0; OA-ReactDiff Task~1 $\le 0.05$~\AA{}: 1) were not backfilled. Deduplicating 4 proposals shared across Task~1 and Task~2 yields \textbf{87 task--target associations} and \textbf{83 independent model guesses} across 44 reactions (Table~\ref{tab:model-dft}). Raw model TS coordinates enter uniform ORCA~5.0.3/B97-3c TS optimization, frequency, bidirectional IRC, and terminal-minimum checks directly (8 cores, 6-hour wall limit per candidate) without pre-optimizing input endpoints.

All 83/83 guesses reached terminal states: \textbf{81 first-order saddles}, \textbf{50 complete chains}, \textbf{45 input-graph consistent} (under common atom correspondence), and \textbf{36 node+input witnessed} (mutually exclusive terminal states: 50 complete chains, 22 non-converged bidirectional IRCs with valid terminal minima, 9 failed terminal minima, 1 unconfirmed TS optimization, and 1 non-first-order stationary point; the effective 50 complete chains include one B-end infrastructure recovery without changing the 83-guess denominator). Across the 87 task--target associations, initial-target recovery concentrates at small initial RMSD (13/17 at $\le 0.05$~\AA{}, 12/20 in $(0.05,0.20]$~\AA{}, 4/20 in $(0.20,0.50]$~\AA{}, 1/20 at $>0.50$~\AA{}, and 0/10 for unknown pairs; 30 positive witnesses from 27 independent guesses, with 2 associations witnessing multiple reference nodes). Because this stratified cohort has unequal per-model sample sizes and is unpaired across reactions, counts are reported for diagnostic calibration rather than as an overall model-success ranking, and unmatched chains cannot be labeled chemically invalid given an incomplete reference library.

\begin{table}[!htbp]
 \centering
 \caption{\textbf{Stratified DFT/IRC calibration of 83 independent model guesses (top) and 87 task--target associations by initial RMSD (bottom).} Counts are diagnostic (no winner bolding).}
 \label{tab:model-dft}
 \normalsize
 \renewcommand{\arraystretch}{1.12}
 \setlength{\tabcolsep}{2pt}
 \begin{tabular*}{\textwidth}{@{\extracolsep{\fill}}lrrrrrrrr@{}}
  \toprule
  \multicolumn{9}{l}{\textit{A. Sampling budget reconciliation ($n=\text{T1}+\text{T2}-\text{shared}$) and layered physical outcomes}}\\
  Generator & T1 / T2 & Shared & $n$ (rxns) & Term./$n$ & Saddle & Complete & \shortstack{Input\\graph} & \shortstack{Node+\\input}\\
  \midrule
  React-OT & 8 / 10 & 1 & 17 (14) & 17 / 17 & 17 & 12 & 10 & 8\\
  RobustTSGen & 8 / 10 & 0 & 18 (16) & 18 / 18 & 16 & 13 & 12 & 10\\
  TS-DFM & 8 / 10 & 2 & 16 (16) & 16 / 16 & 16 & 13 & 11 & 9\\
  MolGEN & 6 / 10 & 1 & 15 (13) & 15 / 15 & 15 & 6 & 6 & 5\\
  OA-ReactDiff & 7 / 10 & 0 & 17 (14) & 17 / 17 & 17 & 6 & 6 & 4\\
  \midrule
  Total & 37 / 50 & 4 & 83 (44) & 83 / 83 & 81 & 50 & 45 & 36\\
  \midrule
  \multicolumn{9}{l}{\textit{B. Initial-target recovery across 87 task--target associations (mutually exclusive counts)}}\\
  Initial RMSD & \multicolumn{2}{r}{Associations} & \multicolumn{2}{r}{Target+input} & \multicolumn{1}{r}{\shortstack{Chain\\failed}} & \multicolumn{2}{r}{\shortstack{Reference\\unavailable}} & \multicolumn{1}{r}{\shortstack{No target\\witness}}\\
  \midrule
  $\le 0.05$~\AA{} & \multicolumn{2}{r}{17} & \multicolumn{2}{r}{13} & \multicolumn{1}{r}{4} & \multicolumn{2}{r}{0} & \multicolumn{1}{r}{0}\\
  $(0.05, 0.20]$~\AA{} & \multicolumn{2}{r}{20} & \multicolumn{2}{r}{12} & \multicolumn{1}{r}{8} & \multicolumn{2}{r}{0} & \multicolumn{1}{r}{0}\\
  $(0.20, 0.50]$~\AA{} & \multicolumn{2}{r}{20} & \multicolumn{2}{r}{4} & \multicolumn{1}{r}{11} & \multicolumn{2}{r}{2} & \multicolumn{1}{r}{3}\\
  $> 0.50$~\AA{} & \multicolumn{2}{r}{20} & \multicolumn{2}{r}{1} & \multicolumn{1}{r}{7} & \multicolumn{2}{r}{8} & \multicolumn{1}{r}{4}\\
  Unknown pair & \multicolumn{2}{r}{10} & \multicolumn{2}{r}{0} & \multicolumn{1}{r}{4} & \multicolumn{2}{r}{6} & \multicolumn{1}{r}{0}\\
  \midrule
  Total & \multicolumn{2}{r}{87} & \multicolumn{2}{r}{30} & \multicolumn{1}{r}{34} & \multicolumn{2}{r}{16} & \multicolumn{1}{r}{7}\\
  \bottomrule
 \end{tabular*}
\end{table}

\FloatBarrier
\section{Limitations and future directions}
\label{app:limitations}

TREK evaluates structural recovery against a frozen source-inclusive inventory: original Transition1x DFT TSs plus same-level-controlled GFN2-xTB new families \citep{bannwarth2019gfn2}, not a uniformly DFT-certified kinetic dataset. All 287 planned reference and 83 model-guess audits reached terminal states (Appendix~\ref{app:dft}), but the 4,127 new families are not exhaustively DFT-certified. RMSD agreement alone does not establish barrier heights, rates, or branching ratios \citep{chemical_reactions, TS_theory, theoretical_reaction, reaction_rate_theory}. Complete recovery refers to the retained original-plus-new target set; finite exploration does not enumerate every accessible TS, and unobserved endpoint pairs remain unlabeled. The protocol controls proposal slots rather than equal runtime (Appendix~\ref{app:runtime}), and checkpoint training provenance varies (Appendix~\ref{app:inference}). These boundaries motivate broader physical verification, cost-aware evaluation, and cleanly trained multi-TS generators.
\endgroup

%% file: Tables/task1.tex
\begin{table}[!htbp]
\centering
\caption{\textbf{Task 1: known-pair generation.} One proposal per productive pair; percentages. Bold marks the maximum within each set, not significance. Source-test bootstrap intervals: Appendix~\ref{app:test-uncertainty}.}
\label{tab:known-pair}
\normalsize
\renewcommand{\arraystretch}{1.12}
\setlength{\tabcolsep}{3pt}
\begin{tabular*}{\textwidth}{@{\extracolsep{\fill}}llccc@{}}
\toprule
Generator & Set & \shortstack{Pair hit\\@0.20~\AA{}} & \shortstack{Pair hit\\@0.50~\AA{}} & \shortstack{All-pair hit\\@0.50~\AA{}}\\

\midrule
React-OT & All & 62.18 & 88.82 & \textbf{71.91}\\
 & Test & \textbf{63.73} & \textbf{88.73} & \textbf{71.19}\\
\addlinespace[3pt]
RobustTSGen & All & 46.49 & \textbf{89.05} & 70.17\\
 & Test & 37.75 & 82.84 & 62.71\\
\addlinespace[3pt]
TS-DFM & All & \textbf{63.24} & 88.58 & 71.07\\
 & Test & 53.43 & 84.31 & 64.41\\
\addlinespace[3pt]
MolGEN & All & 27.73 & 48.04 & 17.35\\
 & Test & 28.92 & 48.53 & 23.73\\
\addlinespace[3pt]
OA-ReactDiff & All & 16.21 & 30.23 & 9.96\\
 & Test & 22.55 & 35.29 & 13.56\\
\bottomrule
\end{tabular*}
\par\smallskip\parbox{\textwidth}{\textbf{All:} 1,666 reactions / 5,928 productive pairs. \textbf{Test:} 59 reactions / 204 pairs. \textbf{Scale:} 29,640 proposals across five generators (1,020 on Test).}
\end{table}

%% file: Tables/task2.tex
\begin{table}[!htbp]
\centering
\caption{\textbf{Task 2: source-inclusive ensemble recovery (\%).} Top-8, round-robin $M=16$, pair gating, exact deduplication. Source/new recalls partition the same one-to-one matching, not independent rematchings. Bold marks each set's maximum in the three primary metrics, not significance.}
\label{tab:ensemble}
\normalsize
\renewcommand{\arraystretch}{1.12}
\setlength{\tabcolsep}{3pt}
\begin{tabular*}{\textwidth}{@{\extracolsep{\fill}}llccccc@{}}
\toprule
Generator & Set & \shortstack{Recall\\@0.20} & \shortstack{Recall\\@0.50} & \shortstack{Complete\\@0.50} & \shortstack{Source recall\\@0.50} & \shortstack{New recall\\@0.50}\\

\midrule
React-OT & All & 52.72 & 74.73 & \textbf{63.27} & 94.90 & 66.59\\
 & Test & \textbf{57.97} & \textbf{81.16} & \textbf{61.02} & 94.92 & 75.68\\
\addlinespace[3pt]
RobustTSGen & All & 41.36 & \textbf{74.78} & 62.00 & 84.93 & 70.68\\
 & Test & 37.20 & 73.91 & 52.54 & 77.97 & 72.30\\
\addlinespace[3pt]
TS-DFM & All & \textbf{53.72} & 74.11 & 62.73 & 95.86 & 65.33\\
 & Test & 46.38 & 75.85 & 52.54 & 89.83 & 70.27\\
\addlinespace[3pt]
MolGEN & All & 45.80 & 67.67 & 55.52 & 85.71 & 60.38\\
 & Test & 43.00 & 68.60 & 49.15 & 84.75 & 62.16\\
\addlinespace[3pt]
OA-ReactDiff & All & 32.00 & 50.91 & 36.43 & 74.67 & 41.31\\
 & Test & 36.71 & 59.42 & 37.29 & 71.19 & 54.73\\
\bottomrule
\end{tabular*}
\par\smallskip\parbox{\textwidth}{\textbf{All:} 5,793 targets = 1,666 source TSs + 4,127 new families; 36,162 slots/model. \textbf{Test:} 207 = 59 + 148; 1,288 slots/model. Thresholds are in \AA{}.}
\end{table}

%% file: Tables/task1_intervals.tex
\begin{table}[!htbp]
\centering
\caption{\textbf{Source-test estimates and 95\% reaction-bootstrap intervals at $0.50$~\AA{}.} 59 reactions, 204 productive pairs, 207 targets; 2,000 whole-reaction resamples. Values are percentages; Task~2 uses the primary Top-8/$M=16$ protocol.}
\label{tab:known-pair-ci}
\normalsize
\renewcommand{\arraystretch}{1.12}
\setlength{\tabcolsep}{3pt}
\begin{tabular*}{\textwidth}{@{\extracolsep{\fill}}lccc@{}}
\toprule
Generator & \shortstack{Task 1\\Pair hit} & \shortstack{Task 2\\Micro recall} & \shortstack{Task 2\\Complete}\\

\midrule
React-OT & 88.73 [83.89, 93.49] & 81.16 [75.00, 87.29] & 61.02 [49.15, 72.88]\\
RobustTSGen & 82.84 [76.27, 89.20] & 73.91 [66.24, 81.10] & 52.54 [38.98, 66.10]\\
TS-DFM & 84.31 [77.94, 89.77] & 75.85 [69.09, 82.10] & 52.54 [38.98, 64.41]\\
MolGEN & 48.53 [41.29, 56.19] & 68.60 [61.29, 76.19] & 49.15 [37.29, 62.71]\\
OA-ReactDiff & 35.29 [27.80, 43.16] & 59.42 [51.78, 67.55] & 37.29 [25.42, 49.15]\\
\bottomrule
\end{tabular*}
\end{table}

%% file: Tables/task2_intervals.tex
\begin{table}[!htbp]
\centering
\caption{\textbf{Train and Validation results (\%).} Train: 1,559 reactions, 5,510 productive pairs, 5,383 targets. Validation: 48 reactions, 214 pairs, 203 targets. Task~2 uses Top-8, round-robin $M=16$, pair gating, exact deduplication.}
\label{tab:ensemble-ci}
\normalsize
\renewcommand{\arraystretch}{1.12}
\setlength{\tabcolsep}{3pt}
\begin{tabular*}{\textwidth}{@{\extracolsep{\fill}}llcccc@{}}
\toprule
Generator & Split & \shortstack{T1 pair hit\\@0.20 / @0.50} & \shortstack{T1 all-pair\\@0.50} & \shortstack{T2 recall\\@0.20 / @0.50} & \shortstack{T2 Complete\\@0.50}\\

\midrule
React-OT & Train & 61.91 / 88.80 & 72.10 & 52.35 / 74.49 & 63.82\\
 & Validation & 67.76 / 89.25 & 66.67 & 57.14 / 74.38 & 47.92\\
\addlinespace[2pt]
RobustTSGen & Train & 46.64 / 89.26 & 70.62 & 41.37 / 74.85 & 62.73\\
 & Validation & 50.93 / 89.72 & 64.58 & 45.32 / 73.89 & 50.00\\
\addlinespace[2pt]
TS-DFM & Train & 63.63 / 88.71 & 71.46 & 54.15 / 74.03 & 63.50\\
 & Validation & 62.62 / 89.25 & 66.67 & 49.75 / 74.38 & 50.00\\
\addlinespace[2pt]
MolGEN & Train & 27.66 / 48.04 & 17.25 & 45.92 / 67.69 & 56.19\\
 & Validation & 28.50 / 47.66 & 12.50 & 45.32 / 66.01 & 41.67\\
\addlinespace[2pt]
OA-ReactDiff & Train & 15.79 / 29.78 & 9.88 & 31.56 / 50.40 & 36.50\\
 & Validation & 21.03 / 36.92 & 8.33 & 38.92 / 55.67 & 33.33\\
\bottomrule
\end{tabular*}
\end{table}

%% file: Tables/supplementary_ci.tex
\begin{table}[!htbp]
\centering
\caption{\textbf{Source-test precision and effective-diversity estimates with 95\% intervals.} A: Task~1 pair hit at $0.20$~\AA{}; B: Task~2 exact recall at $0.20$~\AA{}; C/D: Task~2 recall at $0.50$~\AA{} after within-pair deduplication at $\epsilon=0.05/0.10$~\AA{}. Same 59 reactions, 204 productive pairs, 207 targets; percentages.}
\label{tab:supplement-ci}
\normalsize
\renewcommand{\arraystretch}{1.12}
\setlength{\tabcolsep}{3pt}
\begin{tabular*}{\textwidth}{@{\extracolsep{\fill}}llrr@{}}
\toprule
Setting & Generator & Estimate & 95\% CI\\

\midrule
A & React-OT & 63.73 & [54.17, 72.82]\\
A & RobustTSGen & 37.75 & [29.41, 46.67]\\
A & TS-DFM & 53.43 & [43.94, 62.97]\\
A & MolGEN & 28.92 & [22.44, 35.83]\\
A & OA-ReactDiff & 22.55 & [16.93, 28.95]\\
\midrule
B & React-OT & 57.97 & [50.21, 66.67]\\
B & RobustTSGen & 37.20 & [28.29, 46.55]\\
B & TS-DFM & 46.38 & [38.09, 55.61]\\
B & MolGEN & 43.00 & [36.18, 51.09]\\
B & OA-ReactDiff & 36.71 & [30.22, 43.98]\\
\midrule
C & React-OT & 69.57 & [62.93, 77.49]\\
C & RobustTSGen & 63.29 & [56.22, 71.66]\\
C & TS-DFM & 64.73 & [58.17, 72.43]\\
C & MolGEN & 68.60 & [61.29, 76.19]\\
C & OA-ReactDiff & 56.52 & [48.57, 65.03]\\
\midrule
D & React-OT & 69.57 & [62.93, 77.49]\\
D & RobustTSGen & 63.29 & [56.22, 71.66]\\
D & TS-DFM & 64.73 & [58.17, 72.43]\\
D & MolGEN & 66.67 & [59.07, 74.87]\\
D & OA-ReactDiff & 54.11 & [46.05, 62.90]\\
\bottomrule
\end{tabular*}
\end{table}

%% file: Tables/supplementary_paired.tex
\begin{table}[!htbp]
\centering
\caption{\textbf{Complete model-pair comparisons for Table~\ref{tab:supplement-ci}.} Two-sided paired reaction-label permutations (10,000); Holm correction across ten pairs separately per column. Adjusted $p$ values; bold denotes $p<0.05$.}
\label{tab:supplement-paired}
\normalsize
\renewcommand{\arraystretch}{1.12}
\setlength{\tabcolsep}{3pt}
\begin{tabular*}{\textwidth}{@{\extracolsep{\fill}}lrrrr@{}}
\toprule
Model pair & A & B & C & D\\

\midrule
React-OT / RobustTSGen & \textbf{0.0010} & \textbf{0.0063} & 0.1248 & 0.1092\\
React-OT / TS-DFM & \textbf{0.0235} & \textbf{0.0308} & 0.3402 & 0.2835\\
React-OT / MolGEN & \textbf{0.0010} & \textbf{0.0216} & 1.0000 & 1.0000\\
React-OT / OA-ReactDiff & \textbf{0.0010} & \textbf{0.0010} & \textbf{0.0150} & \textbf{0.0030}\\
RobustTSGen / TS-DFM & \textbf{0.0354} & 0.6234 & 1.0000 & 1.0000\\
RobustTSGen / MolGEN & 0.1630 & 0.9134 & 0.7271 & 1.0000\\
RobustTSGen / OA-ReactDiff & \textbf{0.0235} & 1.0000 & 0.5389 & 0.1272\\
TS-DFM / MolGEN & \textbf{0.0010} & 1.0000 & 1.0000 & 1.0000\\
TS-DFM / OA-ReactDiff & \textbf{0.0010} & 0.1890 & 0.3311 & 0.0768\\
MolGEN / OA-ReactDiff & 0.1873 & 0.6234 & 0.0846 & 0.0594\\
\bottomrule
\end{tabular*}
\end{table}

%% file: Tables/revision_budget_m32.tex
\begin{table}[!htbp]
\centering
\caption{\textbf{Shared-budget prefix scaling: All (1,666 reactions, 5,793 targets) and Test (59, 207).} Pair-gated micro recall (\%), exact deduplication. Per-model All slots: 9,506 ($M=0$), 16,170 ($M=4$), 22,834 ($M=8$), 36,162 ($M=16$), 62,818 ($M=32$). ``---'' means not evaluated.}
\label{tab:budget-m32}
\normalsize
\renewcommand{\arraystretch}{1.12}
\setlength{\tabcolsep}{3pt}
\begin{tabular*}{\textwidth}{@{\extracolsep{\fill}}llcrrrrr@{}}
\toprule
Set & Generator & $\tau$ (\AA{}) & $M=0$ & $M=4$ & $M=8$ & $M=16$ & $M=32$\\

\midrule
All & React-OT & 0.20 & 49.53 & 51.41 & 52.43 & 52.72 & 52.75\\
All & RobustTSGen & 0.20 & 38.15 & 40.08 & 41.12 & 41.36 & 41.43\\
All & TS-DFM & 0.20 & 50.34 & 52.25 & 53.41 & 53.72 & ---\\
All & MolGEN & 0.20 & 22.35 & 31.19 & 37.27 & 45.80 & ---\\
All & OA-ReactDiff & 0.20 & 14.31 & 21.56 & 25.74 & 32.00 & ---\\
\midrule
All & React-OT & 0.50 & 66.63 & 71.22 & 73.69 & 74.73 & 74.97\\
All & RobustTSGen & 0.50 & 66.25 & 71.33 & 73.80 & 74.78 & 74.94\\
All & TS-DFM & 0.50 & 66.05 & 70.76 & 73.16 & 74.11 & ---\\
All & MolGEN & 0.50 & 36.73 & 49.99 & 58.64 & 67.67 & ---\\
All & OA-ReactDiff & 0.50 & 24.56 & 34.73 & 41.33 & 50.91 & ---\\
\midrule
Test & React-OT & 0.20 & 51.69 & 55.07 & 57.49 & 57.97 & 57.97\\
Test & RobustTSGen & 0.20 & 32.85 & 34.30 & 35.75 & 37.20 & 37.20\\
Test & TS-DFM & 0.20 & 41.06 & 43.48 & 45.41 & 46.38 & ---\\
Test & MolGEN & 0.20 & 23.19 & 30.92 & 34.30 & 43.00 & ---\\
Test & OA-ReactDiff & 0.20 & 17.39 & 23.19 & 26.57 & 36.71 & ---\\
\midrule
Test & React-OT & 0.50 & 69.57 & 74.40 & 79.23 & 81.16 & 81.64\\
Test & RobustTSGen & 0.50 & 63.29 & 68.60 & 72.46 & 73.91 & 74.88\\
Test & TS-DFM & 0.50 & 64.73 & 70.05 & 73.91 & 75.85 & ---\\
Test & MolGEN & 0.50 & 38.65 & 48.79 & 57.97 & 68.60 & ---\\
Test & OA-ReactDiff & 0.50 & 28.50 & 37.20 & 45.89 & 59.42 & ---\\
\bottomrule
\end{tabular*}
\end{table}

%% file: Tables/revision_matching_quadrants.tex
\begin{table}[!htbp]
\centering
\caption{\textbf{Stagewise loss decomposition on All ($M=16$, 5,793 targets).} Selection retains $s=4{,}852$ targets (941 lost); allocation retains $u=4{,}837$ (15 lost), identically across models. Remaining losses reflect geometry/diversity under the matching graph.}
\label{tab:matching-quadrants}
\normalsize
\renewcommand{\arraystretch}{1.12}
\setlength{\tabcolsep}{3pt}
\begin{tabular*}{\textwidth}{@{\extracolsep{\fill}}lrrrr@{}}
\toprule
Generator & \shortstack{Selection\\loss} & \shortstack{Capacity\\loss} & \shortstack{Geometry/diversity\\@0.20 / @0.50~\AA{}} & \shortstack{Matched targets\\@0.20 / @0.50~\AA{}}\\

\midrule
React-OT & 941 & 15 & 1,783 / 508 & 3,054 / 4,329\\
RobustTSGen & 941 & 15 & 2,441 / 505 & 2,396 / 4,332\\
TS-DFM & 941 & 15 & 1,725 / 544 & 3,112 / 4,293\\
MolGEN & 941 & 15 & 2,184 / 917 & 2,653 / 3,920\\
OA-ReactDiff & 941 & 15 & 2,983 / 1,888 & 1,854 / 2,949\\
\bottomrule
\end{tabular*}
\end{table}

%% file: Tables/revision_capacity_subset.tex
\begin{table}[!htbp]
\centering
\caption{\textbf{Stratified Task~2 micro recall (\%) at $0.50$~\AA{}.} R/Rob/TS/M/O denote React-OT/RobustTSGen/TS-DFM/MolGEN/OA-ReactDiff. Source inclusion gives every reaction multiple candidate pairs and at least two targets; no single-pair stratum exists. Capacity strata overlap and test different constraints.}
\label{tab:capacity-subset}
\normalsize
\renewcommand{\arraystretch}{1.12}
\setlength{\tabcolsep}{3pt}
\begin{tabular*}{\textwidth}{@{\extracolsep{\fill}}llrrrrrrr@{}}
\toprule
Set & Stratum & Rxns & Targets & R & Rob & TS & M & O\\

\midrule
All & Two total targets & 874 & 1,748 & 89.47 & 87.76 & 89.07 & 87.64 & 73.05\\
All & $\geq3$ total targets & 792 & 4,045 & 68.36 & 69.17 & 67.64 & 59.04 & 41.33\\
All & Multi candidate pair & 1,666 & 5,793 & 74.73 & 74.78 & 74.11 & 67.67 & 50.91\\
All & Total budget sufficient & 1,665 & 5,768 & 74.95 & 74.98 & 74.34 & 67.87 & 51.09\\
All & Pair capacity $u_i=s_i$ & 1,654 & 5,680 & 74.89 & 74.81 & 74.21 & 68.06 & 51.34\\
All & Lossless $u_i=s_i=|\mathcal{C}_i|$ & 1,384 & 3,666 & 88.87 & 88.60 & 88.16 & 82.71 & 63.69\\
\midrule
Test & Two total targets & 30 & 60 & 90.00 & 85.00 & 86.67 & 85.00 & 70.00\\
Test & $\geq3$ total targets & 29 & 147 & 77.55 & 69.39 & 71.43 & 61.90 & 55.10\\
Test & Multi candidate pair & 59 & 207 & 81.16 & 73.91 & 75.85 & 68.60 & 59.42\\
Test & Total budget sufficient & 59 & 207 & 81.16 & 73.91 & 75.85 & 68.60 & 59.42\\
Test & Pair capacity $u_i=s_i$ & 58 & 194 & 80.93 & 73.20 & 75.26 & 69.59 & 59.79\\
Test & Lossless $u_i=s_i=|\mathcal{C}_i|$ & 47 & 125 & 88.80 & 79.20 & 80.80 & 76.80 & 69.60\\
\bottomrule
\end{tabular*}
\end{table}

%% file: Tables/revision_candidate_dedup.tex
\begin{table}[!htbp]
\centering
\caption{\textbf{Candidate deduplication and pair-gate sensitivity at $0.50$~\AA{}.} Top-8/$M=16$; All: 36,162 slots/model and 5,793 targets; Test: 1,288 and 207. Deduplication merges near-identical within-pair proposals before matching; ungated scoring removes pair restrictions. All columns retain the same target inventory.}
\label{tab:candidate-dedup}
\normalsize
\renewcommand{\arraystretch}{1.12}
\setlength{\tabcolsep}{3pt}
\begin{tabular*}{\textwidth}{@{\extracolsep{\fill}}llrrrrr@{}}
\toprule
Set & Generator & \shortstack{$0.05$~\AA{} reps\\/ slots} & \shortstack{Exact\\gated (\%)} & \shortstack{Dedup $.05$\\gated (\%)} & \shortstack{Dedup $.10$\\gated (\%)} & \shortstack{Exact\\ungated (\%)}\\

\midrule
All & React-OT & 9,616 / 36,162 & 74.73 & 66.70 & 66.70 & 86.45\\
All & RobustTSGen & 9,531 / 36,162 & 74.78 & 66.25 & 66.25 & 87.93\\
All & TS-DFM & 10,053 / 36,162 & 74.11 & 66.30 & 66.29 & 86.14\\
All & MolGEN & 33,748 / 36,162 & 67.67 & 67.50 & 66.60 & 87.19\\
All & OA-ReactDiff & 27,935 / 36,162 & 50.91 & 49.68 & 49.16 & 73.85\\
\midrule
Test & React-OT & 344 / 1,288 & 81.16 & 69.57 & 69.57 & 91.30\\
Test & RobustTSGen & 345 / 1,288 & 73.91 & 63.29 & 63.29 & 87.44\\
Test & TS-DFM & 370 / 1,288 & 75.85 & 64.73 & 64.73 & 88.89\\
Test & MolGEN & 1,177 / 1,288 & 68.60 & 68.60 & 66.67 & 91.79\\
Test & OA-ReactDiff & 925 / 1,288 & 59.42 & 56.52 & 54.11 & 78.26\\
\bottomrule
\end{tabular*}
\end{table}

%% file: Tables/hard_core_features.tex
\begin{table}[!htbp]
\centering
\caption{\textbf{First-hit success versus complete-set recovery on All at $0.50$~\AA{}.} 1,666 reactions, Top-8/$M=16$, exact pair-gated matching. The union uses five budgets and is diagnostic, not an equal-cost baseline. No reaction has zero union hits; 352 remain incomplete.}
\label{tab:hard-features}
\normalsize
\renewcommand{\arraystretch}{1.12}
\setlength{\tabcolsep}{3pt}
\begin{tabular*}{\textwidth}{@{\extracolsep{\fill}}lrrrrr@{}}
\toprule
Generator & \shortstack{First-hit\\rxns} & \shortstack{First hit\\(\%)} & \shortstack{Complete\\rxns} & \shortstack{Complete\\(\%)} & \shortstack{Incomplete\\rxns}\\

\midrule
React-OT & 1,660 & 99.64 & 1,054 & 63.27 & 612\\
RobustTSGen & 1,656 & 99.40 & 1,033 & 62.00 & 633\\
TS-DFM & 1,663 & 99.82 & 1,045 & 62.73 & 621\\
MolGEN & 1,648 & 98.92 & 925 & 55.52 & 741\\
OA-ReactDiff & 1,482 & 88.96 & 607 & 36.43 & 1,059\\
Five-model union & 1,666 & 100.00 & 1,314 & 78.87 & 352\\
\bottomrule
\end{tabular*}
\end{table}

%% file: Tables/supplementary_energy.tex
\begin{table}[!htbp]
 \centering
 \caption{\textbf{Reaction-level evidence of electronic-energy diversity.}
 Each event counts reactions containing at least one qualifying new node or family representative, relative to the same-level source TS.
 Energy thresholds are in kcal/mol. The complete DFT cohort and topology-supported subset are reported separately; their denominators are not interchangeable.}
 \label{tab:energy-diversity}
 \normalsize
 \renewcommand{\arraystretch}{1.2}
 \setlength{\tabcolsep}{3pt}
 \begin{tabular*}{\linewidth}{@{\extracolsep{\fill}}lrrrr@{}}
  \toprule
  Scope & \shortstack{Targets /\\reactions} & $\Delta E<0$ & $\Delta E<-0.1$ & $|\Delta E|\leq3$\\
  \midrule
  DFT: frozen cohort & 30 / 20 & 9/20 & 7/20 & 15/20\\
  DFT: topology-supported & 29 / 19 & 8/19 & 6/19 & 15/19\\
  GFN2-xTB: All & 4,127 / 1,666 & 604/1,666 & 551/1,666 & 1,147/1,666\\
  \bottomrule
 \end{tabular*}
\end{table}